%% file: main.tex
\documentclass[10pt,twocolumn,letterpaper]{article}
\usepackage[pagenumbers]{cvpr}
\usepackage[T1]{fontenc}
\usepackage{placeins}

\input{preamble}

\definecolor{cvprblue}{rgb}{0.21,0.49,0.74}
\usepackage[breaklinks,colorlinks,allcolors=cvprblue]{hyperref}
\hypersetup{
  pdftitle={Encode, Mix, then Read: An Adapted Token-Pruning Strategy for Encoder-Free Omnimodal LLMs},
  pdfauthor={Hugo Malard, Michel Olvera, Prem Seetharaman, Slim Essid, Ga\"el Richard, Juan Pablo Bello, St\'ephane Lathuili\`ere},
  pdfsubject={Preprint},
  pdfkeywords={omnimodal language models, token pruning, encoder-free models}
}

\title{Encode, Mix, then Read: An Adapted Token-Pruning Strategy for Encoder-Free Omnimodal LLMs}
\author{%
  Hugo Malard\textsuperscript{1}\quad
  Michel Olvera\textsuperscript{1}\quad
  Prem Seetharaman\textsuperscript{2}\quad
  Slim Essid\textsuperscript{3}\\[3pt]
  Ga\"el Richard\textsuperscript{1}\quad
  Juan Pablo Bello\textsuperscript{4}\quad
  St\'ephane Lathuili\`ere\textsuperscript{5}\\[6pt]
  {\normalsize\textsuperscript{1}LTCI, T\'el\'ecom Paris, Institut Polytechnique de Paris, France}\\[2pt]
  {\normalsize\textsuperscript{2}Adobe Research, USA\quad
   \textsuperscript{3}NVIDIA, France\quad
   \textsuperscript{4}New York University, USA}\\[2pt]
  {\normalsize\textsuperscript{5}Inria at Universit\'e Grenoble Alpes, CNRS, LJK, France}%
}
\date{}

\begin{document}
\maketitle
\input{sec/0_abstract}
\input{sec/1_intro}
\input{sec/2_related_work}

\input{sec/2_analysis_guided_compression}

\input{sec/4_method}
\input{sec/5_experiments}
\input{sec/6_conclusion}

\section*{LLM Usage Statement}
Cursor with GPT-5.6 and Claude Opus 5.5 was used as a writing and coding assistant while
preparing this manuscript. The assistant was
used to revise wording and grammar throughout the paper, and to edit figure-generation scripts. 
The reported experiments and measurements are
the authors', and the authors reviewed the final text and are responsible
for its scientific content.

{\small
\bibliographystyle{ieeenat_fullname}
\bibliography{main}
}

\clearpage
\appendix
\input{sec/7_supplementary}
\end{document}

%% file: preamble.tex
\newcommand{\red}[1]{{\color{red}#1}}

\usepackage{microtype}

\DeactivateWarningFilters

\usepackage{tcolorbox}
\definecolor{findingorder}{HTML}{7A5195}
\definecolor{findingencode}{HTML}{1F77B4}
\definecolor{findingmix}{HTML}{FF7F0E}
\definecolor{findingread}{HTML}{2CA02C}
\newcommand{\encoderegime}{\textbf{\textcolor{findingencode}{Encode}}}
\newcommand{\mixregime}{\textbf{\textcolor{findingmix}{Mix}}}
\newcommand{\readregime}{\textbf{\textcolor{findingread}{Read}}}
\newcommand{\findingref}[2]{%
  \tcbox[on line, colback=#1!85!black, colframe=#1!85!black,
    coltext=white, fontupper=\bfseries, arc=1.2pt, boxrule=0pt,
    boxsep=1.2pt, left=0pt, right=0pt, top=0pt, bottom=0pt]{Finding~#2}%
}
\newcommand{\findingbox}[3]{%
  \par\addvspace{6pt}%
  \noindent\begin{minipage}{\linewidth}%
  \ifdefined\nolinenumbers\nolinenumbers\fi
  \begin{tcolorbox}[
    title={#2},
    colframe=#1!80!black,
    colbacktitle=#1!85!black,
    coltitle=white,
    colback=black!3,
    fonttitle=\small\bfseries,
    fontupper=\small,
    arc=1mm,
    boxrule=0.35pt,
    boxsep=0pt,
    left=5pt,right=5pt,top=4pt,bottom=4pt,
    toptitle=3pt,bottomtitle=3pt,
    before skip=0pt,after skip=0pt]
    #3
  \end{tcolorbox}%
  \end{minipage}\par\addvspace{6pt}%
}

\usepackage{array}
\usepackage{colortbl}
\usepackage{arydshln}
\definecolor{tableflops}{RGB}{246,247,249}
\definecolor{tableoverall}{RGB}{235,244,251}

\newcommand{\AVT}{\texttt{AVT}}
\newcommand{\VAT}{\texttt{VAT}}
\newcommand{\ATV}{\texttt{ATV}}
\newcommand{\VTA}{\texttt{VTA}}

%% file: sec/0_abstract.tex
\begin{abstract}
Encoder-free omnimodal models use a shared model for audio-visual
representation learning and language processing. This end-to-end design adapts
perceptual features to downstream tasks without coordinating separate modality
networks. However, long sequences of raw audio
and visual tokens make inference costly. Pruning could reduce this cost, but
existing methods expect pre-encoded features and a clear encoder boundary;
encoder-free models provide neither. We find that effective pruning must
jointly consider modality ordering, which controls causal information flow, and
depth-dependent token allocation, which follows changing token roles. These
findings yield a training-free strategy that improves the accuracy-compute
trade-off, retaining near-dense accuracy at roughly half the compute cost. They also
allow for more effective adaptations of existing pruning methods to encoder-free models.
\end{abstract}

%% file: sec/1_intro.tex
\section{Introduction}
\label{sec:intro}
\begin{figure}[!t]
    \centering
    \includegraphics[width=\linewidth]{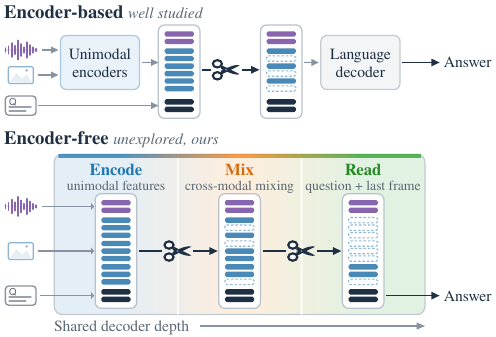}
    \caption{\textbf{From encoder-interface pruning to regime-aware compression.}
    Encoder-based models expose semantically formed unimodal features at a
    natural pruning interface, whereas an encoder-free decoder must itself
    \encoderegime, \mixregime, and
    \readregime{} low-level audio and visual tokens.
    Scissors mark our two pruning steps: after the unimodal features are formed and 
    when the model only needs the answer. Dashed tokens are pruned.}
    \label{fig:two_axes_teaser}
\end{figure}

Encoder-free omnimodal LLMs replace dedicated audio and vision encoders
    with a shared backbone that learns audio-visual representations and performs
    language reasoning jointly, in an end-to-end manner~\cite{gemmateam2026gemma4,thinkingmachines2026inkling}.
This unified design allows perceptual representations to adapt directly
    to downstream objectives and avoids coordinating heterogeneous
    modality-specific networks~\cite{diao2024eve,chen2024solo}.
Yet this architecture is computationally expensive: long sequences of
    low-level audio and visual tokens must pass through the shared LLM decoder, 
    as opposed to encoder-based omni LLMs where the sequence lengths of the modalities are already reduced inside encoders~\cite{qwen3omni,videoLLAMA2,audioFlamingoNext}.
One way to alleviate this processing burden is through token pruning.

However, most existing multimodal token-pruning methods have been developed for encoder-based architectures, 
where compact representations produced by dedicated encoders are typically pruned before being passed to the language model~\cite{tao2025omnizip,ding2026omnisift,yang2025visionzip}.
Other methods also prune tokens within the language-model layers, assuming that 
semantically meaningful features are already available in the earliest layers as a result of prior processing by dedicated encoders~\cite{park2026omnidrop,jung2026fastav}.
Encoder-free models provide no equivalent structure: early audio and visual representations 
are still being constructed within the language model itself~\cite{harwath2026implicit}. Therefore, directly transferring existing 
selectors and pruning schedules risks removing information before it is used to solve the task.
We hypothesize that encoder-free models can nevertheless be pruned safely
    if the pruning regime is adapted to their specific information flow patterns: first, preserving tokens while
    features form; then, removing only structures that are no longer
    required for temporal and multimodal integration; and finally, removing tokens no longer needed for answer readout.

To test this hypothesis, we perform a mechanistic analysis of two
    complementary aspects of computation in encoder-free models.
First, we intervene on modality order to change the information routes
    permitted by causal and local attention.
Second, we trace computation across the language model's depth using representational
    similarity~\cite{kornblith2019similarity} with respect to dedicated encoders and attention-knockout interventions~\cite{geva2023dissecting}.
This analysis yields four findings: (1) modality order changes the
    available cross-modal pathways and prediction accuracy; (2) early layers
    form encoder-like unimodal features; (3) middle layers integrate information across
    video frames and route multimodal information into question tokens; and (4)
    late answer prediction reads from conditioned text tokens and a recent
    visual suffix.
Together, these findings reveal three depth-wise computational regimes:
    \encoderegime,
    \mixregime, and
    \readregime.

We use these findings to design a training-free, regime-aware pruning
    method.
The method organizes the input as audio $\rightarrow$ video
    $\rightarrow$ text (\AVT{}), preserves every token during initial feature
    formation, prunes spatial redundancy independently within each video frame
    after early layers, and in later layers, removes the earlier visual prefix while retaining a visual suffix for readout.
Because visual patches dominate the input length, we compress the visual
    stream while preserving audio and text.
On multiple audio-visual benchmarks, this strategy retains near-full accuracy at approximately half the cost in prefill FLOPs. Moreover, using these findings we improve the effectiveness of encoder-based pruning methods in encoder-free models.

Our contributions are threefold:
\begin{itemize}
    \item We characterize the information flow of encoder-free
        omnimodal LLMs through modality-order interventions, representation
        analysis, and causal pathway knockouts, revealing four findings that
        organize decoder computation into \encoderegime, \mixregime, and \readregime{} regimes.
    \item We translate these findings into a training-free pruning
        strategy that couples modality layout with depth-dependent spatial and
        recency pruning.
    \item We validate the resulting accuracy-compute trade-off across
        audio-visual benchmarks and architectures, and show that these findings also improve existing pruning methods.
\end{itemize}

%% file: sec/2_related_work.tex
\section{Related Work}
\label{sec:related_work}

\noindent\textbf{Encoder-Free Omnimodal LLMs}
    Early encoder-free vision-language models, including
    Fuyu-8B~\cite{adept2023fuyu}, EVE~\cite{diao2024eve}, and
    SOLO~\cite{chen2024solo}, process images and text within a shared LLM
    decoder without relying on a dedicated vision encoder. Subsequent works, including EVEv2, SAIL, and
    OneCat, further develop this architectural paradigm~\cite{diao2025evev2,lei2025sail,
    onecat}. More recently, Gemma-4-12B and Inkling-Small extend this unified architecture to audio,
    vision, and text~\cite{gemmateam2026gemma4,thinkingmachines2026inkling}.
    By jointly learning perceptual representations and language reasoning,
    this unified design eliminates the need for separate modality-specific encoders. However, this simplification is costly, because long sequences of low-level audio and
    visual tokens traverse the shared LLM without prior compression~\cite{gemmateam2026gemma4,efficientTrans}. This cost
    motivates token pruning, but encoder-free models lack the explicit encoder
    boundary on which existing methods rely.

\noindent\textbf{Training-Free Token Pruning in Multimodal LLMs}
    Training-free token pruning reduces inference cost without retraining. In
    encoder-based vision-language models, existing methods prune or merge
    visual tokens using attention, similarity, query
    relevance, or information-based criteria~\cite{chen2024fastv,
    zhang2025sparsevlm,fu2025framefusion,yang2025vflowopt,sun2026ifprune,
    wang2026informationhorizon}. Encoder-based omnimodal methods similarly
    compress encoded audio-visual features either before or within the
    LLM~\cite{tao2025omnizip,yang2026omniselect,jung2026fastav,
    park2026omnidrop}. Despite operating at different locations, these methods
    all operate on unimodal representations already formed by dedicated encoders.
    Their pruning techniques therefore assume that feature extraction is
    complete before LLM processing and that token importance is meaningful
    from its earliest layers. Neither assumption holds for encoder-free architectures, in which the decoder
    must construct the representations itself. Consequently, pruning these models requires
    understanding how token roles evolve across decoder depth.

\noindent\textbf{Information Flow in Multimodal LLMs}
    Geva et al.~\cite{geva2023dissecting} introduce attention knockouts, which
    block selected attention connections to trace causal information flow.
    In multimodal models, Serra et al.~\cite{serra2025narrowgate} identify
    architecture-dependent image-to-text information pathways, including a post-image token
    that mediates visual transfer. Related studies trace auditory and visual
    information in encoder-based omnimodal LLMs~\cite{suharitdamrong2026senses},
    staged image-to-question-to-answer transfer~\cite{zhang2024crossmodalflow},
    and direct versus text-mediated readout~\cite{salazar2026pathways}.
    Concurrent work on encoder-free omnimodal LLMs shows that the early layers of
    Gemma-4-12B and Inkling-Small act as implicit modality
    encoders~\cite{harwath2026implicit}. While this analysis characterizes  early feature formation,
    it does not examine how later layers integrate and read out the resulting representations, nor does it establish when pruning becomes safe. We trace the full
    pathway through feature formation, integration, and readout, then use these
    regimes to determine when and how tokens can be pruned.

%% file: sec/2_analysis_guided_compression.tex
\section{Information Flow in Encoder-Free Omnimodal LLMs}
\label{sec:analysis_guided_compression}

Our goal is to determine when (at which layers) and where (at which token positions) audio or visual tokens can be
pruned from an encoder-free omnimodal model without disrupting the
representations and information pathways needed for prediction. We proceed
in two steps. First, we vary the ordering of audio, video, and question blocks
to assess how causal and local attention constrain information flow. We then
fix the best-performing layout and probe representations and functional
pathways across LLM depth, distinguishing feature formation, cross-modal token
integration, and answer readout. These analyses provide the empirical basis for the pruning strategy in Section~\ref{sec:method}.

We conduct our primary analyses on Gemma-4-12B, an encoder-free omnimodal model that processes raw audio and visual tokens directly within its decoder.
To assess the generalizability of our findings across architectures, we additionally evaluate Inkling-Small. The corresponding analyses appear in
Appendices~\ref{sec:appendix_inkling_cka}
and~\ref{sec:appendix_inkling_order}.
We select AVUT~\cite{yang2025avut} as our primary benchmark because its questions require both acoustic evidence and audio-visual interaction,
and thus well suited to the evaluation of modality-specific disruptions. Additional benchmarks assessing cross-dataset generalization are reported in
Appendix~\ref{sec:detailed_results}.

\input{sec/2_modality_order}
\input{sec/3_depth_analysis}

%% file: sec/2_modality_order.tex
\subsection{Impact of Modality Order on Information Flow}
\label{sec:modality_order}
\begin{figure*}[!t]
    \centering
    \includegraphics[width=0.9\linewidth]{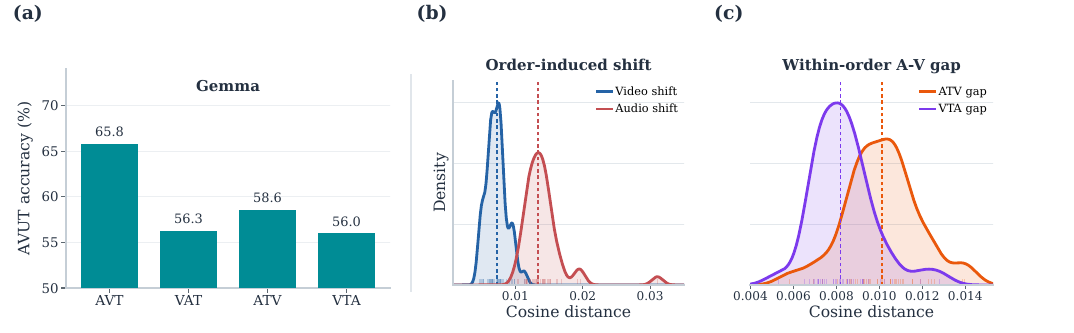}
    \caption{\textbf{Layout accuracy and final-layer representations.}
    (a) AVUT accuracy for all four Gemma modality-block orders.
    (b) Paired final-layer same-modality distances over AVUT clips:
    changing \ATV{} to \VTA{} shifts audio much more than video.
    (c) Paired audio-video distances, under different ordering, showing a smaller gap under
    \VTA{}. Together, (b) and (c) show that placing audio after video moves its
    representation closer to the visual stream. Dashed lines denote medians.}
    \label{fig:order_pca}
\end{figure*}
For this and subsequent sections, we denote modality-block order by concatenating A (audio),
    V (video), and T (question text); for example, \AVT{} places the audio
    block before the video block and the question text.
    Prior work studies positional sensitivity to reordered frames
    in encoder-based MLLMs~\cite{tan2024order}. In contrast, we permute entire
    modality blocks of a fixed input to alter causal
    cross-modal access.
    We investigate how modality order affects performance and information
    flow in encoder-free omnimodal models. To isolate this effect, we compare
    alternative orderings of the same audio, video, and text blocks, then analyze the resulting changes in audio and visual representations.

Unlike encoder-based pipelines, encoder-free models keep raw audio and visual tokens in separate contiguous blocks because these tokens have not yet been transformed into temporally aligned features that can be interleaved.

Moreover, in these encoder-free models, the same transformer processes all modality blocks with a causal mask. Therefore, within this shared backbone, the order of modality blocks
    determines how audio and visual information can propagate. Tokens in the later block
    can attend to the preceding modality, whereas the reverse interaction is
    prohibited by the causal mask. Question placement similarly determines
    which modalities its tokens can access: both audio and video are available
    in \AVT{}, but audio is inaccessible to the question in \VTA{} (the original ordering of Gemma).
    Local sliding-window attention (used every five out of six layers in both Gemma 12B and Inkling Small) further amplifies this order
    effect: in many layers, an earlier modality block lies outside the local
    attention window of the question and answer-generation positions.

We first evaluate the effect of modality order on AVUT.
    As shown in Figure~\ref{fig:order_pca}-(a), Gemma achieves 65.8\%
    accuracy in \AVT{}, compared with 56.3\% in \VAT{}, 58.6\% in \ATV{}, and 56.0\% in \VTA{}.
    Inkling-Small shows the same order sensitivity; we report it in
    Appendix~\ref{sec:appendix_inkling_order}. Changing the original ordering of the modalities
    \VTA{} to \AVT{} significantly improves the accuracy, showing that the
    ordering of the modalities is crucial for the performance of the model.

To identify which modality changes with order,
    Figure~\ref{fig:order_pca}-(b) shows distributions of cosine distances between
    the final-layer mean token representations of the same modality obtained
    under the \VTA{} and \ATV{} orderings. Video distances are shown in blue, and audio distances in red.
    Lower medians indicate less change due to ordering.
    We use this pair because \VTA{} is Gemma's original order and \ATV{}
    is the closest counterfactual that places audio before video while keeping
    the question text between the two other modality blocks. The video distances lie
    substantially closer to zero than the audio distances, showing that visual
    representations are comparatively stable under this change in order. By contrast, the larger
    audio distances show that audio representations shift with order. The same
    paired analysis for the complementary \AVT{} and \VAT{} orderings is reported
    in Appendix~\ref{sec:appendix_order_analysis}.

    Figure~\ref{fig:order_pca}-(c) determines the direction of this audio shift
    by measuring, for each clip and within each order, the cosine distance
    between the final-layer mean audio and video token representations. The
    larger audio-video distance under \ATV{} shows that the audio shift in
    Figure~\ref{fig:order_pca}-(b) moves audio away from video when audio is
    placed first, increasing cross-modal diversity in the token space. This
    pattern is consistent with a tendency for video information to dominate
    multimodal processing: under \VTA{}, audio tokens can attend to the preceding
    video tokens and become more visually oriented, whereas under \ATV{}, the
    causal mask prevents audio tokens from attending to the later video block,
    encouraging them to preserve complementary audio-specific information.

We use \AVT{}, the best-performing layout in our comparison,
    for the remaining analyses. Under this ordering, audio remains causally
    independent of video, while video is placed immediately before the
    question. Since visual tokens are much more numerous than audio tokens in the input sequence, this
    organization suggests preserving the compact audio stream and targeting
    the visual stream for pruning. The following analysis determines when
    and how this pruning can be applied.

\findingbox{findingorder}{Finding 1: Modality order shapes information flow and affects performance.}{%
Changing modality order affects audio representations much more than
video representations and changes how distinct the two modalities remain.
These changes significantly impact final performance of the model.}

%% file: sec/3_depth_analysis.tex
\subsection{\encoderegime: Local Feature Formation}
\label{sec:depth_analysis}
\begin{figure}[!ht]
    \centering
    \includegraphics[width=0.96\linewidth]{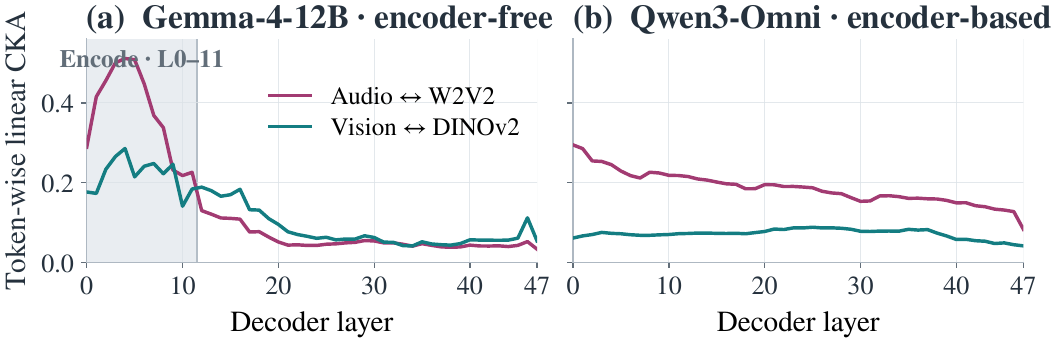}
    \caption{\textbf{Feature formation across decoder depth.}
    Token-wise linear CKA between audio tokens and Wav2Vec2 features (magenta)
    and visual tokens and DINOv2 features (green), using the \AVT{} layout.
    Gemma develops
    an early encoder-similarity peak, whereas encoder-based Qwen3-Omni lacks the
    same internal rise. Alternative modality orders are
    reported in Appendix~\ref{sec:appendix_inkling_cka}.}
    \label{fig:two_axes_cka}
\end{figure}

\textbf{Similarity to dedicated encoders.}
    Figure~\ref{fig:two_axes_cka} compares the information encoded per layer for both 
    encoder-free (Gemma, Figure~\ref{fig:two_axes_cka}-(a)) and encoder-based (Qwen3-Omni, Figure~\ref{fig:two_axes_cka}-(b)) omni models.
    At each layer, we extract the audio  and visual tokens separately and compute
    linear centered kernel alignment (CKA)~\cite{kornblith2019similarity} with frozen 
    Wav2Vec2\cite{w2v2} features for audio, and DINOv2\cite{dinov2} features for video. 
    Results for alternative backbones are reported in
    Appendix~\ref{sec:appendix_inkling_cka}.

    For centered token-feature matrices $X_\ell$ and $Y$, the score is
    \begin{equation}
        \operatorname{CKA}(X_\ell,Y)
        = \frac{\|X_\ell^\top Y\|_F^2}
        {\|X_\ell^\top X_\ell\|_F\,\|Y^\top Y\|_F}.
        \label{eq:encoder_cka}
    \end{equation}
    Reference feature sequences are linearly resampled along the token index
    to match the corresponding decoder stream. We compute scores per clip
    and average them with weights proportional to the stream's token count.
    Higher CKA indicates greater similarity in representational structure.

As shown in Figure~\ref{fig:two_axes_cka}, Gemma's audio and visual CKA first
    increase, peak within the first few layers, and then decrease substantially
    through the early-to-middle decoder. Inkling exhibits a similar profile,
    although with a smaller visual peak (Appendix~\ref{sec:appendix_inkling_cka}).
    The encoder-based Qwen3-Omni reference does not show the same initial increase: its audio and visual
    features have already passed through dedicated encoders before entering
    the language model, and hence their similarity to encoder features decreases across layers.
    The relevant distinction is the depth profile,
    rather than the absolute CKA magnitude across architectures. These curves
    support an early feature-formation role inside encoder-free decoders;
    their later decline also indicates a change in representational structure.
    This agrees with Harwath et al.~\cite{harwath2026implicit} that implicit
    encoding continues through layer 11 (L11), but extends their analysis by showing that those embeddings are similar 
    to existing dedicated unimodal encoders and identifying a first
    similarity peak by L7.

CKA reaches its first peak by L7 (or slightly before, depending on the modality), indicating that semantic encoder-like
features have formed. After this peak, the representations remain relatively
close to unimodal encoder features and continue unimodal refinement through
L11. We call this feature-formation regime, spanning L0-L11, \encoderegime.
We treat L7 as the earliest pruning
decision point within \encoderegime, rather than its endpoint. Beginning pruning
at this point maximizes compute savings while preserving the remaining
unimodal processing.
\findingbox{findingencode}{Finding 2: Early layers form encoder-like unimodal features.}{%
Audio and visual tokens reach peak similarity to representations from dedicated unimodal encoders
after a few layers, while unimodal feature processing persists through later layers.
This observation motivates modality-specific pruning from the first similarity peak onward.}

\subsection{\mixregime: Temporal processing and information merging}
\label{sec:mix_analysis}
Once local features have formed, we trace temporal integration, transfer to the
question, and late answer readout.

\begin{figure}[!ht]
    \centering
    \includegraphics[width=\linewidth,trim=0 0 190bp 0,clip]{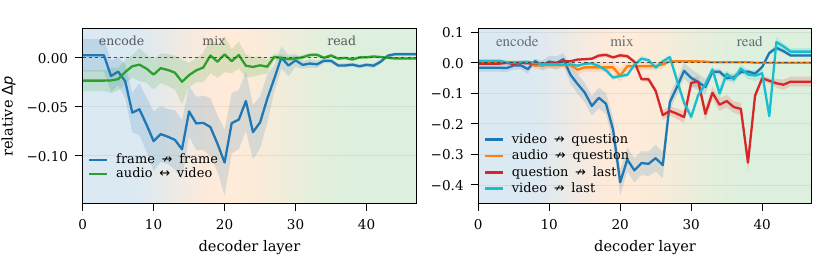}
    \caption{\textbf{Mixing pathways across decoder depth in Gemma under \AVT{}.}
    Curves
    and shading show means and standard errors; negative values indicate
    pathways that support the correct prediction.}
    \label{fig:two_axes_locality}
\end{figure}

\begin{figure}[!ht]
    \centering
    \includegraphics[width=0.9\linewidth,trim=205bp 0 0 0,clip]{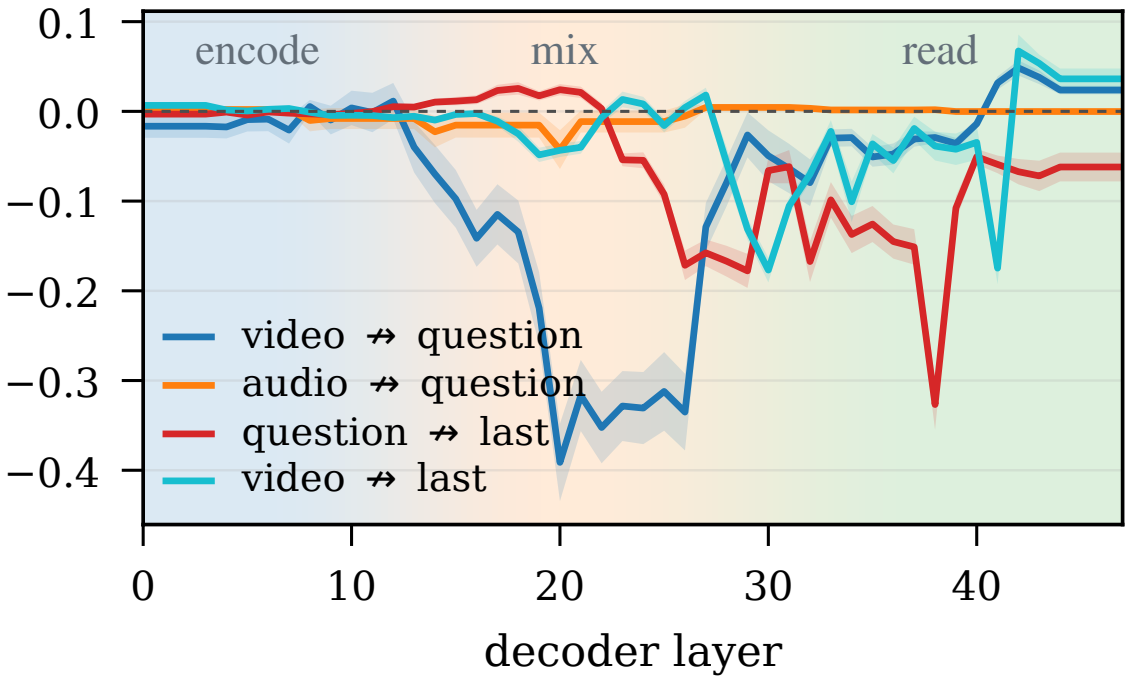}
    \caption{\textbf{Information flow across depth in Gemma under \AVT{}.}
    Curves and shading
    show means and standard errors. Negative values indicate
    pathways supporting the correct prediction.}
    \label{fig:two_axes_knockout}
\end{figure}

\textbf{Attention knockout.}
    To identify which attention pathways the correct prediction depends on, we adopt the attention-knockout intervention
    introduced by Geva et al.~\cite{geva2023dissecting}. For a source token set $S$ and target
    set $T$, we block $T$'s queries from attending to $S$'s keys across all
    heads, leaving the remaining mask entries unchanged. We denote this
    intervention $S\!\nrightarrow\!T$. 
    The intervention is applied within
    a seven-layer window centered at $\ell$, swept across decoder depth.
    Because Gemma inserts a full-attention layer every six
    layers, a seven-layer window contains at least one such layer while
    retaining enough depth resolution to localize pathway changes.
    We measure the relative change in correct-answer probability:
    \begin{equation}
        \Delta p_{S\nrightarrow T}(\ell)
        = \frac{p_{\mathrm{ko}}(\ell)-p_0}{p_0},
        \label{eq:attention_knockout}
    \end{equation}
    where $p_0$ and $p_{\mathrm{ko}}$ are the baseline and intervened
    probabilities. Figures~\ref{fig:two_axes_locality}
    and~\ref{fig:two_axes_knockout} report means and standard errors over 92
    correctly answered audio-visual questions. More negative
    values indicate a larger drop in correct-answer probability; near-zero values indicate
    limited sensitivity to that particular cut.

\textbf{Reading the pathway plots.}
    Figure~\ref{fig:two_axes_locality} blocks attention between
    different video frames or between audio and video.
    Figure~\ref{fig:two_axes_knockout} instead blocks transfers from
    audio-visual tokens to the question, and from the question or video to
    \emph{Last}, the final prefix position used to predict the answer.
    The horizontal axis is the knockout window's center, not an isolated
    intervened layer.

In the first few layers, the cross-frame curve is close to zero before
    becoming substantially negative after the feature encoding peak depicted in Figure~\ref{fig:two_axes_cka}
    (Figure~\ref{fig:two_axes_locality} in blue).
    Thus, the earliest layers process frames almost
    independently, whereas later layers encode temporal information, making
    use of multiple frames. After the initial feature encoding peak, cross-frame knockouts produce continuous
    negative changes through the early-to-middle layers, with their largest
    effects around L20-24
    (Figure~\ref{fig:two_axes_locality}). 
    By contrast, audio-video cuts have only a small effect on answer
    probability on this subset, suggesting a limited contribution from direct
    audio-to-video attention.

    In Figure~\ref{fig:two_axes_knockout},
    blocking video-to-question attention produces an even larger decrease,
    reaching roughly $\Delta p=-0.4$ around L20--24 before weakening near L29.
    These temporal-integration and information-transfer processes remain
    active through L29. We call this integration regime, spanning L12--L29,
    \mixregime.
    Audio content is also transferred into question tokens, although
    this effect appears small in Figure~\ref{fig:two_axes_knockout}. The
    seven-layer sweep spreads the contribution of each full-attention
    layer across neighboring local attention layers, flattening the
    audio-to-question peak (as audio sits on the other side of the token sequence in \AVT{}). When repeating the intervention without windowing
    and evaluating only the full-attention layers, blocking audio-to-question
    transfer has a substantially larger impact. We report this experiment in
    Appendix~\ref{sec:appendix_fullattn_knockout}.

Although similarity to standalone encoders has already peaked,
    visual tokens are still being used, as they support temporal integration and transfer evidence
    into question tokens. This dependence motivates pruning spatially within each frame after L7 
    while retaining every frame for temporal integration.
\findingbox{findingmix}{Finding 3: Middle layers integrate temporal information and transfer multimodal information to text tokens.}{%
After local features form, middle layers integrate information
across frames and transfer audio-visual information into question states. This observation motivates
reducing spatial redundancy as soon as features contain semantic information (L7) while retaining every frame.}

\subsection{\readregime: answer extraction from question and last visual tokens}
Figure~\ref{fig:two_axes_knockout} shows that
    question-to-Last knockouts become strongly negative in later layers.
    Interestingly, video-to-Last cuts also remain important after the video-to-question
    pathway has weakened.
    Therefore, after audio-visual evidence enters question-text tokens, the final
    prefix position reads both these conditioned text tokens and visual tokens
    during answer extraction.
    After multimodal transfer weakens near L29, these readout dependencies
    persist from L30 through the final layer, L47. We call this
    answer-extraction regime, spanning L30--L47, \readregime.
    This differs from the sequential
    modality-to-question-to-Last route reported for the encoder-based models
    in~\cite{suharitdamrong2026senses}: late visual access remains important
    in our encoder-free \AVT{} setting.
    Interestingly, although Qwen3-Omni also shows late
    question-to-Last dependence, its late video-to-Last effect remains near
    zero. This contrast implies a different late-pruning strategy for the
    encoder-based architecture; its curve is shown in
    Appendix~\ref{sec:appendix_qwen_readout}.


Under \AVT{}, the visual stream is the final modality block before
    the question, and its recent
    suffix remains accessible to nearby readout queries in sliding-window
    layers. A position-aware knockout confirms this recency effect:
    blocking the first, middle, or last third of the visual sequence shows that
    late answer prediction depends almost exclusively on the last visual
    tertile (Appendix~\ref{sec:appendix_visual_tertiles}).
    Late video-to-Last dependence calls for retaining a
    recent visual buffer after mixing, while potentially pruning earlier tokens.
\findingbox{findingread}{Finding 4: Late readout depends on text and recent visual tokens.}{%
The final prefix position (used for generation) reads conditioned text and visual states. After
mixing, answer prediction depends primarily on question text and a recent
visual suffix, motivating aggressive pruning of earlier visual tokens.}

\textbf{Summary of the processing regimes.}
Together, these analyses distinguish three overlapping processing regimes.
Early layers construct largely unimodal and framewise audio and visual features
(\encoderegime). Intermediate layers
integrate evidence across time and transfer audio-visual information into
question-text tokens, bringing modality-specific evidence together with the
question context (\mixregime). Later layers use these
conditioned text states together with
the final modality
block (video under \AVT{}) to predict the answer at the final prefix position
(\readregime). Modality order determines
which information routes are available; these depth-dependent regimes identify
when those routes matter and motivate the regime-aware pruning recipe that
follows.

%% file: sec/4_method.tex
\begin{figure*}[!t]
    \centering
    \begingroup
    \setlength{\unitlength}{\linewidth}
    \begin{picture}(1,0.035)
        \put(0.175,0.0175){\makebox(0,0){\scriptsize Based on \findingref{findingorder}{1}}}
        \put(0.365,0.0175){\makebox(0,0){\scriptsize Based on \findingref{findingencode}{2} \& \findingref{findingmix}{3}}}
        \put(0.835,0.0175){\makebox(0,0){\scriptsize Based on \findingref{findingread}{4}}}
    \end{picture}
    \endgroup
    \includegraphics[width=\linewidth]{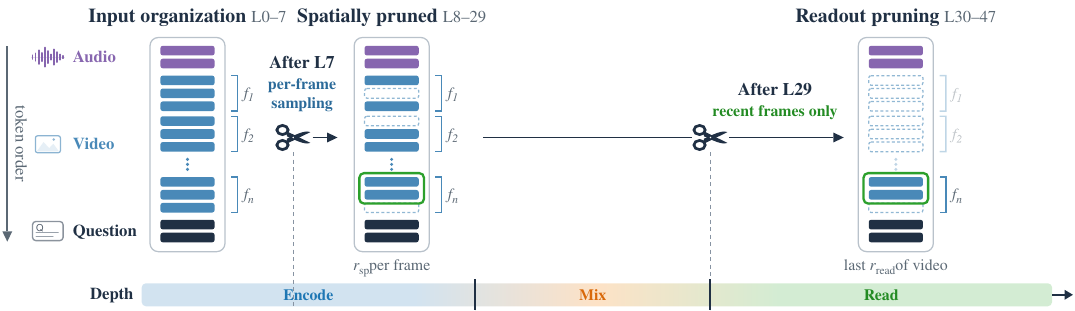}
    \caption{\textbf{Regime-aware pruning in the shared decoder.}
    After L7, per-frame FPS reduces visual patches while retaining every frame;
    after L29, only a recent visual suffix is kept. Audio and question tokens
    remain intact; dashed tokens are pruned.}
    \label{fig:method_overview}
\end{figure*}
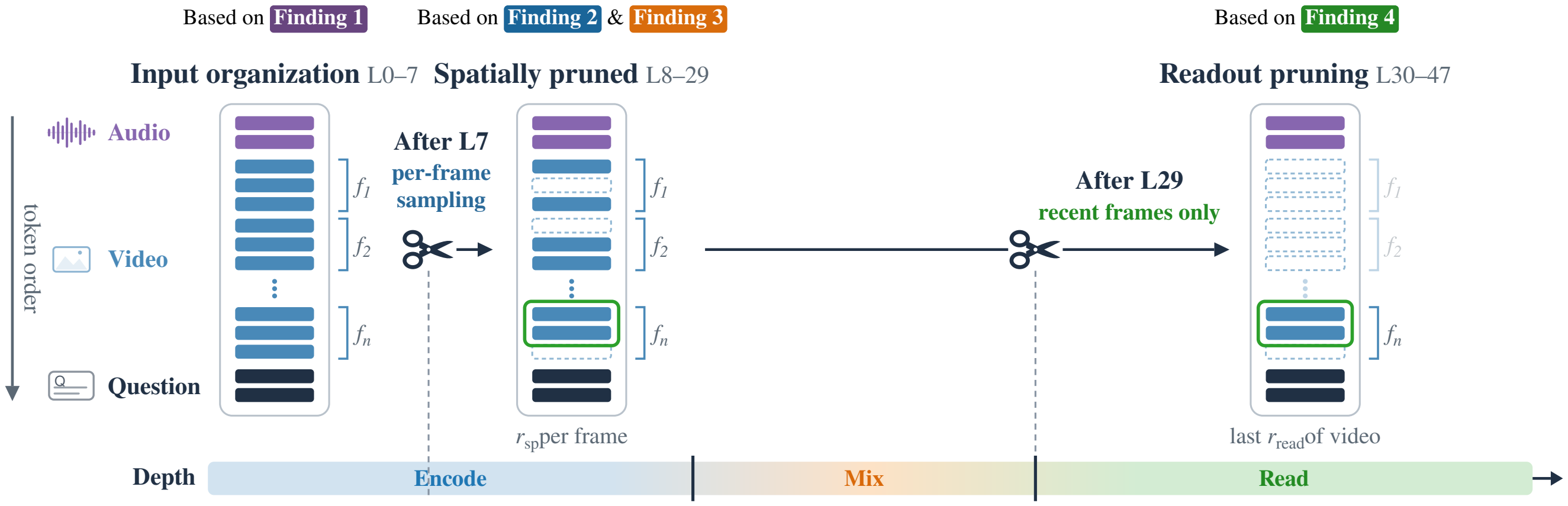

\section{Regime-Aware Pruning}
\label{sec:method}
Figure~\ref{fig:method_overview} presents the complete regime-aware recipe,
derived from the four findings in
Section~\ref{sec:analysis_guided_compression}. We first organize the input as
\AVT{}, preserve all tokens during early feature formation, prune patches
within each frame after L7, and retain a recent visual suffix after L29. These
three changes are training-free and modify only the model's forward pass.

\textbf{Input organization.} Based on
    \findingref{findingorder}{1}, we use the \AVT{} order established
    in Subsection~\ref{sec:modality_order} and compress the visual patch stream,
    preserving audio and text tokens throughout the
    decoder. 
    The input stack in Figure~\ref{fig:method_overview} depicts this \AVT{}
    input organization.

    This choice targets the stream that dominates the token budget: for
    a 30-second Gemma clip, the input contains approximately 750 audio tokens
    (one per 40\,ms), compared with up to 8,400 visual tokens at 1\,fps~\cite{gemmateam2026gemma4}.

\textbf{Spatial pruning.} \findingref{findingmix}{3} motivates
    spatial pruning after L7, where we retain a fraction
    $r_{\mathrm{sp}}$ of the patch tokens within each frame using cosine
    farthest-point sampling (FPS~\cite{gonzalez1985clustering}).
    The analysis motivates the timing and the per-frame
    constraint, but not a unique selector. We use FPS as a training-free,
    parameter-free way to retain diverse hidden states; other within-frame
    diversity selectors are compatible with the same regime-aware schedule
    (different methods are explored in
    Appendix~\ref{sec:appendix_spatial_selector}).
    Within each frame, we normalize the tokens, initialize the keep set
    with the patch closest to the frame mean, and greedily add cosine-distant
    patches until reaching the target budget. Selection is performed
    independently per frame. This
    reduces spatial redundancy while preserving temporal coverage during
    mixing and transfer into question-text states. Spatial pruning in
    Figure~\ref{fig:method_overview} illustrates this per-frame selection.

\textbf{Readout pruning.} After L29, we retain the last fraction
    $r_{\mathrm{read}}$ of the remaining visual patches in sequence order and
    discard the earlier patches, consistent with \findingref{findingread}{4}.
    Although recency-based pruning has been explored in encoder-based
    models, our method derives a regime-specific readout rule from the
    information flow of an encoder-free decoder. Under \AVT{}, the visual
    block immediately precedes the question, so sliding-window attention
    preserves access to its recent suffix during the \readregime{} regime, while placing earlier
    visual tokens outside the local window in most layers. By coupling
    modality order with the measured transition from mixing to readout, our
    method identifies both which visual tokens to retain and the depth at
    which the remaining prefix can be removed.
    This second pruning step is performed after the main
    mixing interval and preserves a recent visual buffer for late answer
    extraction. Recency pruning in Figure~\ref{fig:method_overview} shows
    the retained suffix next to the question tokens.

%% file: sec/5_experiments.tex
\section{Experiments}
\label{sec:experiments}
We first test whether the proposed pruning strategy succeeds for the reasons
predicted by our findings, and then compare it with
state-of-the-art token-pruning methods across audio-visual benchmarks. Our main
ablation experiments use Gemma~4~\cite{gemmateam2026gemma4} on
AVUT~\cite{yang2025avut}. We further evaluate the method on other omnimodal
benchmarks in Section~\ref{sec:benchmark_generalization}.
Zero-shot architectural transfer results on the encoder-free
Inkling-Small~\cite{thinkingmachines2026inkling} backbone are reported in
Appendix~\ref{sec:appendix_architecture_transfer}.

We compare dense \AVT{} inference with
\texttt{FastAV}~\cite{jung2026fastav},
\texttt{OmniDrop}~\cite{park2026omnidrop}, and our regime-aligned approach.
These baselines prune within the language-model stack and can therefore be
adapted to encoder-free models. Because official \texttt{OmniDrop} code is
unavailable, we reimplement its decoder-side pruning without the
intra-modal pruning, which is not directly applicable in an encoder-free model.
We report decoder prefill FLOPs (i.e., the FLOPs of the model's initial forward
pass) relative to dense inference and the
corresponding task performance. Unless stated otherwise, our method retains
$r_{\mathrm{sp}}{=}0.6$ of the patches in each frame after L7 and the most
recent $r_{\mathrm{read}}{=}0.3$ of the surviving visual tokens after L29,
using 54.8\% of dense decoder prefill FLOPs. Appendix~\ref{sec:appendix_compute_sweep}
shows that our advantage over existing methods persists across multiple
compute budgets.

\subsection{Validating the Proposed Pruning Strategy}
\label{sec:strategy_demonstration}

\begin{table}[t]
\centering
\caption{\textbf{Progressive computational gain of the proposed strategy on
AVUT.} Accuracy and decoder prefill FLOPs are percentages. Each row adds
the intervention motivated by the cited information-flow finding.}
\label{tab:component_ablation}
\scriptsize
\setlength{\tabcolsep}{4.0pt}
\begin{tabular}{@{}lcc@{}}
\toprule
\textbf{Configuration} & \textbf{Acc.} & \textbf{FLOPs} \\
\midrule
Dense \VTA{} (original Gemma)& 56.0 & 100.0 \\
Reorder to dense \AVT{} (\findingref{findingorder}{1}) & 65.8 & 100.0 \\
$+$ intra-frame pruning (\findingref{findingencode}{2} + \findingref{findingmix}{3}) & 63.5 & 68.6 \\
$+$ recent visual suffix (\findingref{findingread}{4}) & 63.4 & 54.8 \\
\bottomrule
\end{tabular}
\end{table}

\begin{table}[t]
\centering
\caption{\textbf{Finding-aligned pruning design ablations on AVUT.}
Accuracy and decoder prefill FLOPs are percentages. The spatial-depth block
reports spatial pruning alone; subsequent blocks include both stages, with
spatial pruning fixed at L7. Bold marks
the analysis-predicted choices; all runs use the native attention mask.}
\label{tab:regime_ablations}
\scriptsize
\setlength{\tabcolsep}{3.5pt}
\begin{tabular}{@{}llcc@{}}
\toprule
\textbf{Component} & \textbf{Variant} & \textbf{Acc.} & \textbf{FLOPs} \\
\midrule
\shortstack[l]{Spatial-pruning depth} & L2  & 61.4 & 64.6 \\
              & \textbf{L7}  & 63.5 & 68.6 \\
\midrule
\shortstack[l]{Readout-pruning depth} & L23 & 61.5 & 50.2 \\
           & \textbf{L29} & 63.4 & 54.8 \\
           & L35 & 63.1 & 59.4 \\
\midrule
\shortstack[l]{Visual-token retention} & earliest 30\%  & 21.9 & 54.8 \\
            & uniform 30\% & 55.7 & 54.8 \\
            & \textbf{most recent 30\%}  & 63.4 & 54.8 \\
\midrule
Spatial selection & \textbf{per-frame FPS}  & 63.4 & 54.8 \\
                  & global FPS & 61.3 & 54.8 \\
\bottomrule
\end{tabular}
\end{table}

\begin{table*}[t]
\centering
\caption{\textbf{Comparison across audio-visual benchmarks.}
Accuracy and decoder prefill FLOPs are percentages.}
\label{tab:two_axes_benchmarks}
\scriptsize
\setlength{\tabcolsep}{3.5pt}
\begin{tabular}{@{}lcccccc@{}}
\toprule
 & \multicolumn{2}{c}{\textbf{AVUT}} & \textbf{Daily-Omni} & \textbf{WorldSense} & \multicolumn{2}{c}{\textbf{AVHBench (Acc./F1)}} \\
\cmidrule(lr){2-3} \cmidrule(lr){6-7}
\textbf{Method} & \textbf{Acc.} & \textbf{FLOPs} & \textbf{Acc.} & \textbf{Acc.} & \shortstack{\textbf{Audio-driven Video}\\\textbf{Hallucination}} & \shortstack{\textbf{Video-driven Audio}\\\textbf{Hallucination}} \\
\midrule
Dense \AVT{} & 65.8 & 100.0 & 63.8 & 45.7 & 84.9/85.0 & 68.6/65.2 \\
\texttt{FastAV} ($k{=}0.15$) & 14.3 & 57.8 & 21.2 & 35.4 & 79.2/77.6 & 62.0/51.8 \\
\texttt{OmniDrop} ($p_f{=}0.64$) & 57.4 & 57.4 & 58.1 & 42.9 & 82.8/82.4 & 64.8/57.1 \\
\midrule
\textbf{Ours (FPS + recency)} & 63.4 & 54.8 & 63.3 & 44.3 & 85.1/85.7 & 70.0/68.2 \\
\bottomrule
\end{tabular}
\end{table*}

Table~\ref{tab:component_ablation} constructs the method in the same order as
the findings. Reordering the prompt from Gemma's native \VTA{} layout to
\AVT{} raises accuracy by 9.8 points without changing compute
(\findingref{findingorder}{1}). Once encoder-like features have formed, the
spatial pruning lowers prefill FLOPs to 68.6\% while retaining 63.5\%
accuracy (\findingref{findingencode}{2} and \findingref{findingmix}{3}). After
multimodal mixing, keeping the recent visual suffix lowers compute further to
54.8\% with only a 0.1-point additional decrease
(\findingref{findingread}{4}). The complete strategy therefore preserves
63.4\% accuracy (within 2.4 points of dense \AVT{}) while removing 45.2\%
of decoder prefill FLOPs.

Table~\ref{tab:regime_ablations} tests the analysis-derived decisions rather
than treating layer depth as a free hyperparameter. Pruning at L2 interrupts
the \encoderegime{} regime before the unimodal feature peak, whereas waiting until L7
improves accuracy by 2.1 points. Similarly, readout pruning at L23 interrupts
the \mixregime{} regime and loses 1.9 points relative to L29. Waiting until L35 spends
more compute without improving on L29, consistent with the finding that the
relevant transition occurs when mixing weakens near L29. Performance thus
varies across layers in the specific pattern predicted by the discovered
processing regimes: \textbf{the method works because its pruning points follow those
regime boundaries, rather than from sensitivity to arbitrary
layer selection}.

Token-selection ablations further support the spatial and positional
findings. At matched compute, retaining the most recent visual tokens improves
over uniform retention by 7.7 points and over the earliest tokens by 41.5
points, confirming that \readregime{} depends on the recent visual suffix. Per-frame FPS
also improves over global FPS by 2.1 points because it preserves coverage of
every frame during temporal integration in \mixregime. Together, the cumulative and
controlled results show that the accuracy-compute trade-off follows the ~~~~~~~~~~~~~
\encoderegime--\mixregime--\readregime{} analysis used to construct the method.

\subsection{Generalization Across Benchmarks}
\label{sec:benchmark_generalization}

For each baseline, we select the evaluated hyperparameter setting whose decoder
prefill FLOPs are closest to our 54.8\% operating point, and use that setting
across all four benchmarks.
Table~\ref{tab:two_axes_benchmarks} compares our method with existing pruning
approaches across four omnimodal benchmarks. On AVUT, our method improves over
\texttt{OmniDrop} by 6 accuracy points while using less compute.
\texttt{FastAV} falls below chance and frequently fails to produce a valid
answer option: its prefix-retention policy removes recent audio-visual tokens,
precisely the tokens that our analysis identifies as important during late
readout. On Daily-Omni, our method remains within 0.5 points of dense inference
and improves over \texttt{OmniDrop} by 5.2 points. On WorldSense, it improves
over \texttt{OmniDrop} by 1.4 points while remaining 1.4 points below dense
inference. On AVHBench, it even exceeds dense inference on both directional
hallucination tasks: by 0.2 accuracy and 0.7 F1 points for audio-driven video
hallucination, and by 1.4 accuracy and 3.0 F1 points for video-driven audio
hallucination. Removing redundant visual tokens may reduce spurious evidence
during generation, thereby reducing hallucinations despite substantially lower computational cost. Category-level results and the remaining AVHBench subsets are
provided in Appendix~\ref{sec:detailed_results}.

\subsection{Comparison and Adaptation to Existing Pruning Methods}
\label{sec:sota_comparison}

\begin{figure}[t]
    \centering
    \includegraphics[width=0.94\linewidth]{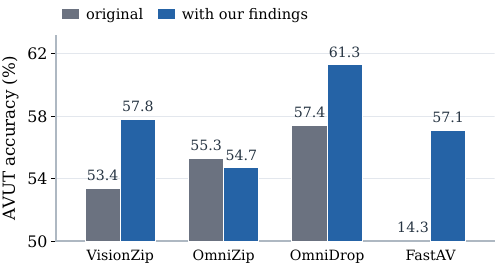}
    \caption{\textbf{Adapting prior pruning methods using the discovered
    processing regimes.} AVUT accuracy for each original method and its finding-aligned adaptation.}
    \label{fig:prior_method_adaptation}
\end{figure}

In order to see if our findings can be generalized to other methods, we adapt
four representative encoder-based pruning methods:
\texttt{VisionZip}~\cite{yang2025visionzip},
\texttt{OmniZip}~\cite{tao2025omnizip},
\texttt{OmniDrop}~\cite{park2026omnidrop}, and
\texttt{FastAV}~\cite{jung2026fastav}, to the same
$\approx54\%$ prefill-FLOPs budget.
We move pre-LLM unimodal pruning from
raw input embeddings (L0) to the post-feature-formation point (L7), and delay
in-LLM pruning until mixing weakens (L29). 
When moving the pruning layers, we adjust each method's retention
hyperparameters so that its original and adapted variants use approximately
the same amount of compute (we detail the adaptation process in Appendix~\ref{sec:appendix_readapt}).
The finding-aligned adaptations
improve three of the four methods: $+4.4$ points for \texttt{VisionZip},
$+3.9$ points for \texttt{OmniDrop}, and $+42.8$ points for \texttt{FastAV};
\texttt{OmniZip} changes by $-0.6$ points
(Figure~\ref{fig:prior_method_adaptation}). 
The gains across distinct pruning
rules show that the \encoderegime--\mixregime--\readregime{} boundaries are useful beyond our method.
\texttt{OmniZip} is the exception because it searches for audio-visual
correspondences under a shared-space assumption, whereas, as mentioned in Section~\ref{sec:depth_analysis}, representations remain
largely unimodal during \encoderegime. Our full regime-aligned method remains strongest, reaching 63.4\% at matched compute.

%% file: sec/6_conclusion.tex
\section{Conclusion}
\label{sec:conclusion}

Encoder-free omnimodal models move modality encoding into the shared decoder.
We identify three depth-dependent regimes: \encoderegime{} forms local unimodal
features, \mixregime{} integrates temporal and cross-modal evidence, and \readregime{} extracts
the answer from conditioned text and recent visual tokens. Because causal
attention acts directly on raw modality blocks, their order determines which
streams can exchange information. We show that order reshapes audio
representations and accuracy, then choose \AVT{} to preserve complementary
audio evidence while keeping video close to the readout.

Guided by these regimes, our training-free method delays pruning until
features form, preserves temporal coverage, and removes early visual tokens in the sequence
after mixing. It retains near-dense performance at roughly half the prefill
FLOPs across benchmarks and improves existing pruning methods when their cuts
are aligned with the same regimes. Results show that effective pruning in encoder-free models should follow the
information flow across depth.

%% file: sec/7_supplementary.tex
\twocolumn[{%
\begin{@twocolumnfalse}
\section{Additional Representation and Information-Flow Analyses}
\label{sec:appendix_analysis}

\subsection{Cross-Architecture and Modality-Order Representation Analysis}
\label{sec:appendix_inkling_cka}

    \captionsetup{type=figure}
    \centering
    \includegraphics[width=0.92\linewidth]{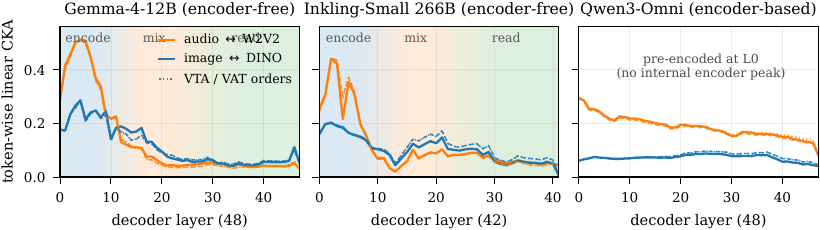}
    \caption{\textbf{Feature formation across architectures and modality orders.}
    Token-wise linear CKA between audio states and Wav2Vec2 features (orange),
    and between visual states and DINOv2 features (blue), for \AVT{}, \VTA{},
    and \VAT{}. Gemma and Inkling-Small exhibit an early encoder-similarity
    rise across layouts, although Inkling's visual peak is less pronounced.
    The encoder-based Qwen3-Omni reference begins with already-encoded sensory
    features and lacks the same internal rise.}
    \label{fig:appendix_inkling_cka}
\end{@twocolumnfalse}
}]

Figure~\ref{fig:appendix_inkling_cka} provides the cross-architecture CKA
and modality-order comparisons omitted from the main figure for readability.
The consistent early rise supports the feature-formation interpretation beyond
one modality order and beyond Gemma's architecture.

\textbf{Alternative unimodal reference encoders.}
We additionally test whether the early CKA peak depends on the reference
encoder. On AVUT, token-wise audio CKA peaks at L5 with BEATs
(0.353) and at L6 with CLAP (0.382), close to the L4 peak obtained with
Wav2Vec2. For vision, on 200 DOCCI images, CKA peaks at L7 with both DINOv2
(0.837) and CLIP ViT-B/16 (0.698). Thus, although the absolute CKA magnitude
depends on the reference encoder, the conclusion that encoder-like features
form in the early decoder layers is unchanged.

\subsection{Inkling-Small Modality-Order Comparison}
\label{sec:appendix_inkling_order}

\begin{table}[!htbp]
\centering
\caption{\textbf{Modality-order accuracy on Inkling-Small.} We report the
four AVUT layouts.}
\label{tab:appendix_inkling_order}
\small
\setlength{\tabcolsep}{12pt}
\begin{tabular}{@{}lc@{}}
\toprule
\textbf{Order} & \textbf{Accuracy (\%)} \\
\midrule
\AVT{} & 65.7 \\
\VAT{} & 63.4 \\
\ATV{} & 60.2 \\
\VTA{} & 53.4 \\
\bottomrule
\end{tabular}
\end{table}

Across the four evaluated layouts, Inkling-Small shows the same qualitative
preference as Gemma: the two orders that place both sensory streams before the
question outperform \VTA{}, which places audio after the question. Within the
two layouts that place the question last, placing audio before video remains
preferable: \AVT{} exceeds \VAT{} by 2.3 points. The newly evaluated \ATV{}
layout reaches 60.2\%, between \VAT{} and \VTA{}.

\subsection{Modality-Order Generalization Across Layouts and Datasets}
\label{sec:appendix_order_analysis}

\begin{figure}[!htbp]
    \centering
    \includegraphics[width=\linewidth]{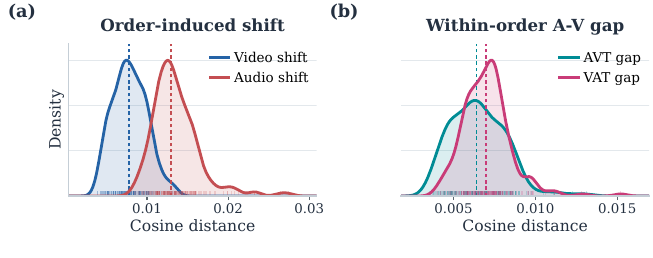}
    \caption{\textbf{Order-dependent representation shifts under \AVT{} and
    \VAT{}.} We repeat the paired final-layer analysis from
    Figure~\ref{fig:order_pca}(b--c) but using other orders. Reversing the audio and
    video blocks shifts audio more than video, while the within-order
    audio-visual gap still changes, although more modestly. Rug marks denote clips and dashed
    lines denote medians.}
    \label{fig:appendix_order_copying_avt_vat}
\end{figure}

Figure~\ref{fig:appendix_order_copying_avt_vat} shows audio-visual and
audio-to-audio distances under the \AVT{} and \VAT{} modality orders, repeating
the analysis from Figure~\ref{fig:order_pca} with a different pair of orders.
The largely stable visual
representation and stronger audio displacement (although the difference is less pronounced than 
the comparison between \VTA{} and \ATV{}) indicate that the later audio
stream absorbs information from the preceding visual stream under \VAT{}.
These observations are consistent with the main-paper findings and show that
this audio behavior does not depend on the positions of the text tokens.

\begin{table}[!htbp]
\centering
\caption{\textbf{Cross-dataset modality-order validation on Daily-Omni.}
Dense Gemma-4-12B accuracy under the same 1-fps, at-most-60-frame evaluation
and parsing protocol for all 1,197 questions.}
\label{tab:appendix_daily_order}
\small
\setlength{\tabcolsep}{11pt}
\begin{tabular}{@{}lcc@{}}
\toprule
\textbf{Order} & \textbf{Accuracy (\%)} \\
\midrule
\AVT{} & \textbf{63.8}  \\
\VAT{} & 57.9 \\
\ATV{} & 61.3 \\
\VTA{} & 58.2 \\
\bottomrule
\end{tabular}
\end{table}

Table~\ref{tab:appendix_daily_order} confirms that the modality-order effect
is not specific to AVUT. The same \AVT{} layout is strongest on Daily-Omni,
exceeding \ATV{} by 2.5 points and \VAT{}/\VTA{} by 5.6--5.9 points. Thus,
putting the audio stream before the visual stream provides substantial benefits
on another dataset as well.

\subsection{Full-Attention-Layer Only Information Flow}
\label{sec:appendix_fullattn_knockout}

\begin{figure}[!htbp]
    \centering
    \includegraphics[width=0.9\linewidth]{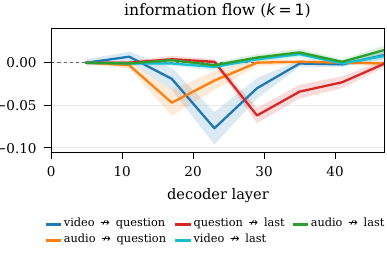}
    \caption{\textbf{Single-layer knockouts at Gemma's full-attention
    layers.} We repeat the information-flow intervention under \AVT{} with
    $k=1$, masking one full-attention layer at a time and leaving all
    sliding-window layers unchanged. Curves and shading show means
    and standard errors.}
    \label{fig:appendix_fullattn_knockout}
\end{figure}

Figure~\ref{fig:appendix_fullattn_knockout} isolates the global-attention layers
that permit global audio-to-text access (in \AVT{}). Blocking audio-to-question transfer
causes a clear probability decrease at L17 ($\Delta p\approx-0.05$) and remains
negative at L23 ($\Delta p\approx-0.02$), confirming that audio evidence enters
question states during the \mixregime{} phase. These layer-local effects are more
pronounced than in the seven-layer sweep in
Figure~\ref{fig:two_axes_knockout}, where overlapping windows spread the
contribution of each full-attention layer across neighboring centers and
flatten the apparent audio-to-question peak.

\subsection{Encoder-Based Readout Pathways}
\label{sec:appendix_qwen_readout}

\begin{figure}[!htbp]
    \centering
    \includegraphics[width=0.9\linewidth]{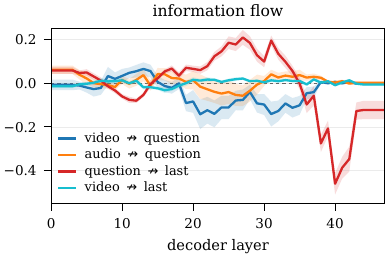}
    \caption{\textbf{Information flow across depth in Qwen3-Omni.}
    Seven-layer attention knockouts on the model's native interleaved
    audio-video layout, using 24 correctly answered audio-visual questions.
    Curves and shading show means and standard errors.}
    \label{fig:appendix_qwen_knockout}
\end{figure}

Qwen3-Omni exhibits strong late question-to-Last dependence, while its
late video-to-Last knockout effect remains near zero, consistent with
\cite{suharitdamrong2026senses}. This contrasts with encoder-free models, whose
late video-to-Last knockout effect is much stronger.

\subsection{Position-Based Visual Readout Knockout}
\label{sec:appendix_visual_tertiles}

\begin{figure}[!htbp]
    \centering
    \includegraphics[width=0.9\linewidth]{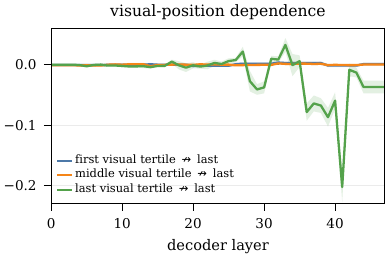}
    \caption{\textbf{Late readout is localized to the final visual
    tertile.} Under \AVT{}, we divide the visual sequence into first, middle,
    and last thirds and independently block the final prefix position
    (\emph{Last}) from attending to each third. Each point applies the knockout
    within a seven-layer window centered at the plotted layer. Curves and
    shading show means and standard errors.}
    \label{fig:appendix_visual_tertiles}
\end{figure}

To determine which visual positions support late answer extraction, we
split each visual sequence into three contiguous, equally sized groups in
sequence order and repeat the video-to-Last knockout for each group separately.
Blocking the first or middle tertile has almost no effect across depth. In
contrast, blocking the last tertile causes a sustained probability decrease in
the \readregime{} regime, with the largest drop near L41
($\Delta p\approx-0.20$; Figure~\ref{fig:appendix_visual_tertiles}). Thus, the
late video-to-Last dependence in Figure~\ref{fig:two_axes_knockout} is localized
to the recent end of the visual stream, directly supporting suffix retention
after mixing.

\subsection{Cross-Dataset Stability of Gemma's Depth Regimes}
\label{sec:appendix_cross_dataset_analysis}

\begin{figure}[!t]
    \centering
    \includegraphics[width=\linewidth]{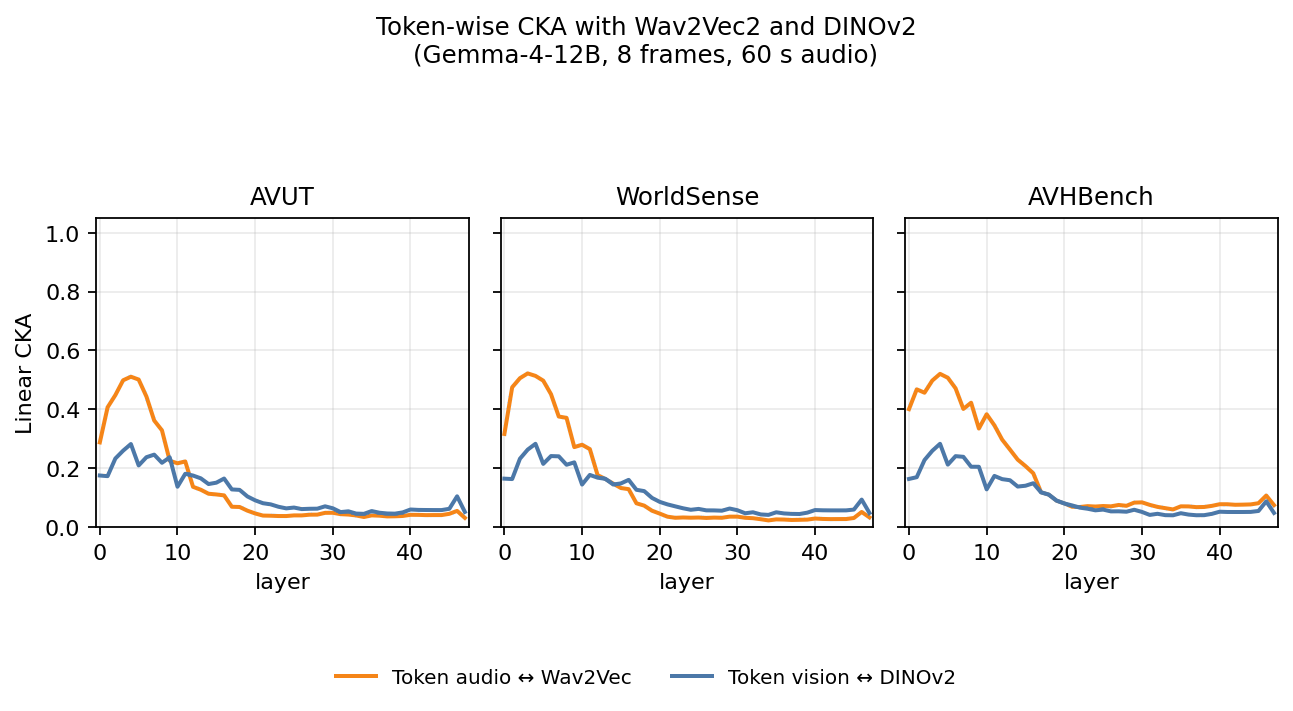}
    \caption{\textbf{Feature formation across datasets in Gemma.}
    Token-wise linear CKA with Wav2Vec2 and DINOv2 under \AVT{} on AVUT,
    WorldSense, and AVHBench.}
    \label{fig:appendix_cross_dataset_cka}
\end{figure}

\begin{figure}[!t]
    \centering
    \includegraphics[width=0.92\linewidth]{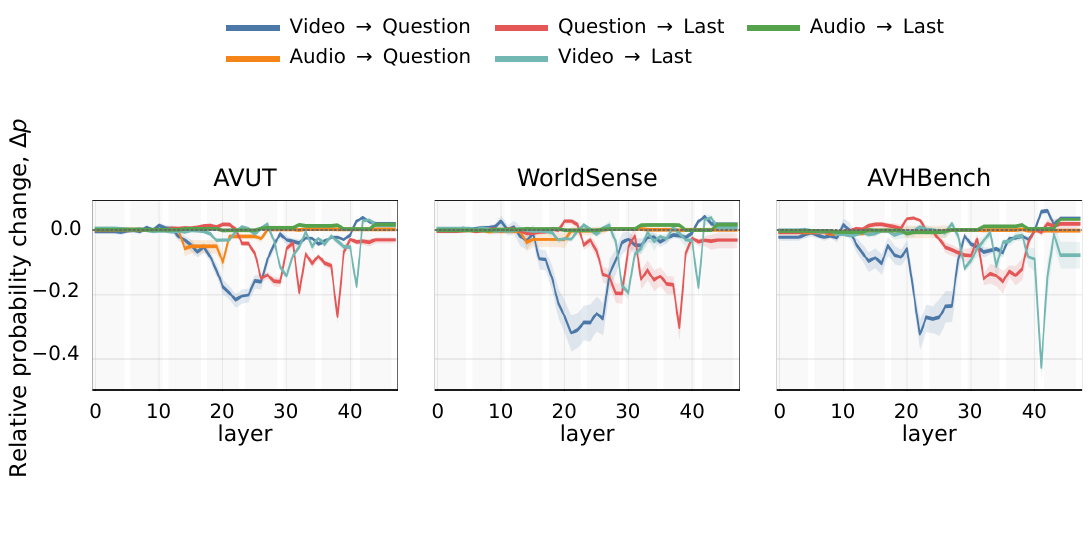}
    \caption{\textbf{Information flow across datasets in Gemma.}
    We repeat the seven-layer attention-knockout analysis under \AVT{} on
    AVUT, WorldSense, and AVHBench. The vertical axis reports the relative
    change in correct-answer probability after blocking the indicated
    pathways; curves and shading show means and standard errors. Negative
    values identify pathways that support the correct prediction.}
    \label{fig:appendix_cross_dataset_knockout}
\end{figure}

Figure~\ref{fig:appendix_cross_dataset_cka} shows that the early
feature-formation pattern is stable across datasets. Audio CKA reaches its
maximum roughly at the same depth on all three benchmarks, while visual CKA peaks within the
same early region and both similarities subsequently decrease. AVHBench has a
more gradual audio decline, but the location of the initial peak is unchanged.
Thus, the early encoder-like phase is not an artifact of AVUT's questions or
videos.

The knockout results in
Figure~\ref{fig:appendix_cross_dataset_knockout} likewise preserve the
coarse ordering of the later regimes. Blocking Video-to-Question transfer has
the dominant mid-depth effect on every dataset, with the strongest decrease
around L21-L25. Question-to-Last dependence emerges later, and direct
Video-to-Last effects are concentrated at late layers. Their precise magnitude
and location are dataset dependent. Taken together, these results support a dataset-stable
\emph{encode--mix--read} progression.

\subsection{Readout Pathways in Inkling-Small}
\label{sec:appendix_inkling_readout}

\begin{figure*}[!htbp]
    \centering
    \def\inklingflowlegend{%
        \resizebox{\linewidth}{!}{\scriptsize
        \textcolor[HTML]{4C78A8}{\rule{1.2em}{0.7pt}} Video $\to$ Question\quad
        \textcolor[HTML]{F58518}{\rule{1.2em}{0.7pt}} Audio $\to$ Question\quad
        \textcolor[HTML]{E45756}{\rule{1.2em}{0.7pt}} Question $\to$ Last\quad
        \textcolor[HTML]{72B7B2}{\rule{1.2em}{0.7pt}} Video $\to$ Last\quad
        \textcolor[HTML]{54A24B}{\rule{1.2em}{0.7pt}} Audio $\to$ Last}}
    \def\inklingregimes{%
        \makebox[0.10\linewidth]{\scriptsize\bfseries\color{findingencode}Encode}%
        \makebox[0.43\linewidth]{\scriptsize\bfseries\color{findingmix}Mix}%
        \makebox[0.43\linewidth]{\scriptsize\bfseries\color{findingread}Read}}
    \begin{minipage}[t]{0.49\linewidth}
        \centering
        \textbf{(a)}\par\vspace{0.5mm}
        \inklingflowlegend
        \vspace{-1.5mm}

        \inklingregimes\par\vspace{1mm}
        \includegraphics[width=0.90\linewidth]{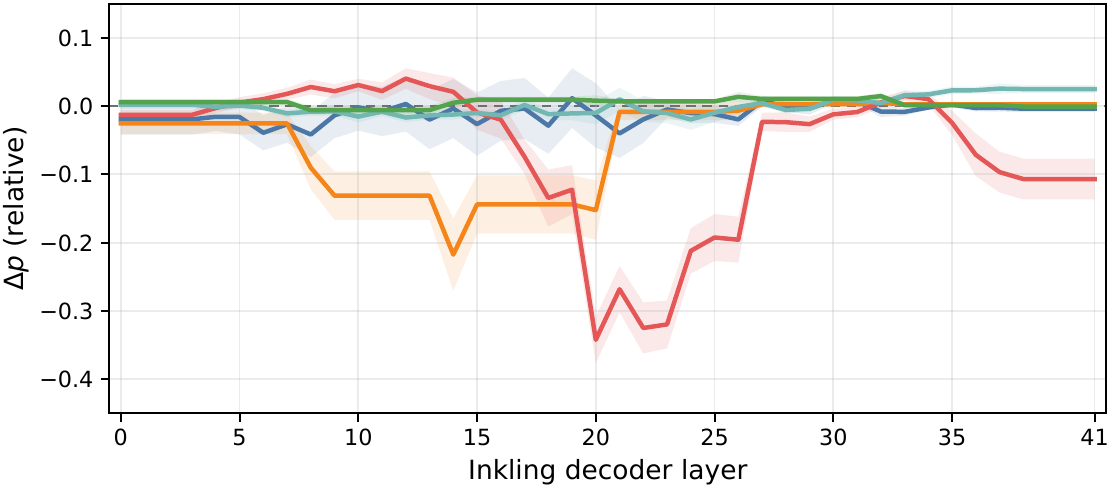}
    \end{minipage}\hfill
    \begin{minipage}[t]{0.49\linewidth}
        \centering
        \textbf{(b)}\par\vspace{0.5mm}
        \inklingflowlegend
        \vspace{-1.5mm}

        \inklingregimes\par\vspace{1mm}
        \includegraphics[width=0.90\linewidth,trim=0 65 0 50,clip]{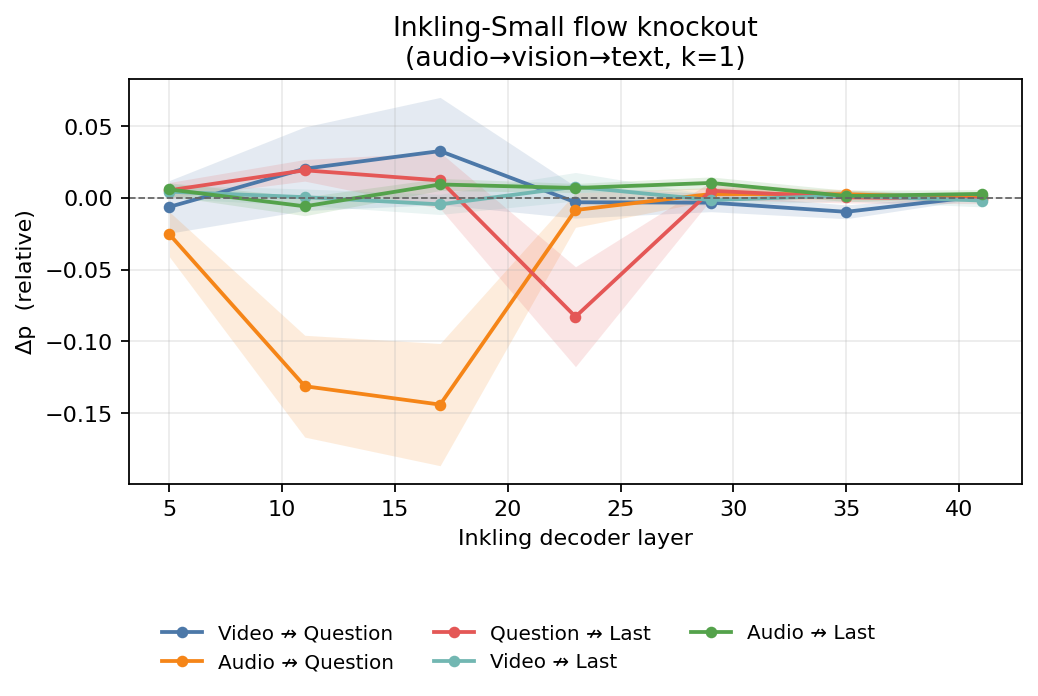}
    \end{minipage}
    \caption{\textbf{Readout-pathway knockouts on Inkling-Small.}
    (a) Seven-layer attention-knockout windows are swept across the 42-layer
    decoder under \AVT{}. (b) Single-layer knockouts are applied only at
    Inkling's full-attention layers. Curves and shading show the mean relative
    change in correct-answer probability and its standard error.
    Negative values identify pathways that support the correct prediction.}
    \label{fig:appendix_inkling_readout}
\end{figure*}

Figure~\ref{fig:appendix_inkling_readout}(a) provides preliminary functional
evidence for a readout transition in Inkling-Small. Blocking Question-to-Last
attention produces the dominant effect,
with the largest probability decrease around L20--L23
($\Delta p\approx-0.35$). In contrast, the direct Video-to-Last and
Audio-to-Last effects remain close to zero across depth. Compared with Gemma,
Inkling therefore shows a weaker recency effect in which the output
position directly reads the final tokens of the last modality, plausibly
because it consolidates sensory evidence into the question states more fully
before readout. Thus, after modality
information has entered the question states, the output position reads the
answer primarily through those question states rather than directly from the
sensory blocks. The location of this transition is consistent with mapping
Gemma's L29 readout boundary to Inkling L23 by relative depth.

The full-attention-only intervention in
Figure~\ref{fig:appendix_inkling_readout}(b) sharpens this localization:
Audio-to-Question has its clearest negative effects at L11 and L17, whereas
Question-to-Last exhibits an isolated decrease at L23, and both direct
modality-to-Last pathways remain near zero. The absence of a corresponding
Question-to-Last effect at L35 or L41 suggests that the late tail in the
seven-layer sweep is contributed primarily by the sliding-window layers
included in each wider intervention, while the full-attention readout
transition is concentrated near L23.

\section{Detailed Benchmark Results}
\label{sec:detailed_results}
\raggedbottom
\begingroup
\renewcommand{\red}[1]{#1}

This appendix reports the category-level results underlying
Table~\ref{tab:two_axes_benchmarks}. All methods within each benchmark use the
same inputs and evaluation protocol; bold indicates the best result in each
row (including ties).

\begin{center}
\begin{minipage}{\columnwidth}
\centering
\captionsetup{type=table}
\caption{\textbf{Fine-grained AVUT and Daily-Omni accuracy.}
\red{Our complete method applies spatial pruning after L7 and retains the
final 30\% of visual tokens after L29.}}
\label{tab:breakdown}
\scriptsize
\setlength{\tabcolsep}{3.2pt}
\resizebox{\columnwidth}{!}{%
\begin{tabular}{@{}lccccc@{}}
\toprule
 & \textbf{Dense} & \textbf{FastAV} & \textbf{OmniDrop} & \multicolumn{2}{c}{\textbf{Ours}} \\
\cmidrule(lr){5-6}
 & \AVT{} & $k{=}0.15$ & $p_f{=}0.64$ & suffix 30\% & + spatial 40\% \\
\midrule
\multicolumn{6}{@{}l}{\emph{AVUT}} \\
Overall & \red{\textbf{65.8}} & \red{14.3} & \red{57.4} & \red{64.5} & \red{63.4} \\
Audio Event Location & \red{\textbf{54.8}} & \red{8.9} & \red{44.0} & \red{49.4} & \red{53.6} \\
Audio OCR Matching & \red{\textbf{71.7}} & \red{17.9} & \red{61.6} & \red{70.7} & \red{69.7} \\
Audio Object Matching & \red{\textbf{59.9}} & \red{13.5} & \red{51.5} & \red{58.9} & \red{55.6} \\
Audio Information Extraction & \red{\textbf{86.4}} & \red{17.4} & \red{77.5} & \red{86.1} & \red{85.4} \\
Audio Content Counting & \red{41.0} & \red{12.8} & \red{36.8} & \red{\textbf{44.4}} & \red{38.5} \\
Audio Character Matching & \red{\textbf{62.6}} & \red{12.6} & \red{55.8} & \red{60.1} & \red{60.1} \\
\midrule
\multicolumn{6}{@{}l}{\emph{Daily-Omni}} \\
Overall & \red{\textbf{63.8}} & \red{21.2} & \red{58.1} & \red{63.1} & \red{63.3} \\
Event Sequence & \red{52.6} & \red{14.1} & \red{46.7} & \red{52.3} & \red{\textbf{55.2}} \\
AV Event Alignment & \red{\textbf{56.3}} & \red{19.3} & \red{50.4} & \red{54.2} & \red{52.9} \\
Inference & \red{\textbf{78.6}} & \red{28.6} & \red{69.5} & \red{\textbf{78.6}} & \red{77.9} \\
Reasoning & \red{\textbf{81.7}} & \red{23.4} & \red{67.4} & \red{80.0} & \red{79.4} \\
Context understanding & \red{59.6} & \red{24.9} & \red{\textbf{60.1}} & \red{\textbf{60.1}} & \red{58.5} \\
Comparative & \red{68.7} & \red{24.4} & \red{\textbf{69.5}} & \red{67.9} & \red{\textbf{69.5}} \\
Duration 30\,s & \red{\textbf{64.3}} & \red{28.1} & \red{61.5} & \red{63.8} & \red{63.7} \\
Duration 60\,s & \red{\textbf{63.3}} & \red{13.1} & \red{54.0} & \red{62.2} & \red{62.9} \\
\bottomrule
\end{tabular}
}
\end{minipage}
\end{center}

\red{\textbf{Overall performance.}
Our complete method remains within 2.4 points of dense on AVUT and within
0.5 points on Daily-Omni, despite removing most visual tokens.}

\red{\textbf{Category-level exceptions.}
Suffix retention is best for AVUT audio-content counting, while the complete
method is best for Daily-Omni event sequencing, suggesting that the retained
tokens preserve temporal evidence particularly well.}

\begin{center}
\begin{minipage}{\columnwidth}
\centering
\captionsetup{type=table}
\caption{\textbf{AVHBench results by subset.} Binary entries report Acc./F1/Yes rate; caption entries
report METEOR/CIDEr/BLEU-4. Bold marks the best Acc./F1 or caption score.}
\label{tab:avhbench_parsed}
\footnotesize
\setlength{\tabcolsep}{1.5pt}
\resizebox{\columnwidth}{!}{%
\begin{tabular}{@{}lcccc@{}}
\toprule
\textbf{Method} & \shortstack{\textbf{Audio hall.}\\Acc./F1/Yes} &
\shortstack{\textbf{Video hall.}\\Acc./F1/Yes} &
\shortstack{\textbf{AV matching}\\Acc./F1/Yes} &
\shortstack{\textbf{Caption}\\M/C/B4} \\
\midrule
Dense \AVT{} & 68.6/65.2/40.2 & 84.9/85.0/50.7 & \textbf{54.7/63.8}/75.2 & \textbf{22.9/.344/6.0} \\
\texttt{FastAV} & 62.0/51.8/28.9 & 79.2/77.6/42.8 & 51.0/10.2/4.5 & 15.6/.156/3.2 \\
\texttt{OmniDrop} & 64.8/57.1/32.1 & 82.8/82.4/47.4 & 51.3/51.0/49.3 & 12.3/.073/1.7 \\
Ours & \textbf{70.0/68.2}/44.5 & \textbf{85.1/85.7}/53.8 & 54.2/57.0/56.6 & 20.2/.315/5.2 \\
\bottomrule
\end{tabular}
}
\end{minipage}
\end{center}

\begin{table}[!t]
\centering
\caption{\textbf{Fine-grained WorldSense accuracy.}
\red{Our method applies spatial pruning after L7 and suffix retention after L29.}}
\label{tab:breakdown_ws}
\scriptsize
\renewcommand{\arraystretch}{0.9}
\setlength{\tabcolsep}{5pt}
\begin{tabular}{@{}lccc@{}}
\toprule
 & \textbf{Dense \AVT{}} & \textbf{OmniDrop} & \red{\textbf{Ours}} \\
\midrule
Overall & \red{\textbf{45.7}} & \red{42.9} & \red{44.3} \\
\addlinespace
\multicolumn{4}{@{}l}{\emph{Task domain}} \\
Understanding & \red{\textbf{45.3}} & \red{43.3} & \red{43.6} \\
Reasoning & \red{\textbf{51.4}} & \red{49.5} & \red{50.2} \\
Recognition & \red{\textbf{42.7}} & \red{38.9} & \red{41.3} \\
\addlinespace
\multicolumn{4}{@{}l}{\emph{Content domain}} \\
Music & \red{\textbf{45.3}} & \red{44.8} & \red{43.8} \\
Culture \& Politics & \red{\textbf{46.6}} & \red{44.7} & \red{44.0} \\
Tech \& Science & \red{\textbf{52.2}} & \red{46.3} & \red{50.2} \\
Daily Life & \red{\textbf{43.2}} & \red{40.0} & \red{43.0} \\
Film \& TV & \red{44.9} & \red{\textbf{45.4}} & \red{42.5} \\
Sports & \red{\textbf{45.6}} & \red{42.1} & \red{45.1} \\
Performance & \red{\textbf{43.8}} & \red{39.7} & \red{39.7} \\
Games & \red{42.9} & \red{39.9} & \red{\textbf{43.3}} \\
\addlinespace
\multicolumn{4}{@{}l}{\emph{Task type}} \\
Spatial Relation & \red{\textbf{40.6}} & \red{35.5} & \red{37.6} \\
Audio Change & \red{\textbf{36.1}} & \red{34.9} & \red{34.9} \\
Temporal Localization & \red{\textbf{32.0}} & \red{31.4} & \red{\textbf{32.0}} \\
Audio Counting & \red{24.4} & \red{\textbf{28.9}} & \red{22.2} \\
Video Emotions & \red{\textbf{62.5}} & \red{60.4} & \red{60.4} \\
Event Sorting & \red{31.0} & \red{39.2} & \red{\textbf{39.8}} \\
Event Recognition & \red{\textbf{62.3}} & \red{54.9} & \red{58.2} \\
Attribute Recognition & \red{\textbf{54.7}} & \red{46.4} & \red{51.4} \\
Audio Recognition & \red{43.1} & \red{41.4} & \red{\textbf{46.6}} \\
Human-object Interaction & \red{\textbf{43.3}} & \red{36.2} & \red{41.7} \\
Audio Source Localization & \red{\textbf{43.3}} & \red{42.5} & \red{38.3} \\
Attribute Reasoning & \red{\textbf{55.4}} & \red{52.9} & \red{52.9} \\
Temporal Prediction & \red{\textbf{50.9}} & \red{44.5} & \red{48.2} \\
Object Counting & \red{\textbf{39.5}} & \red{31.2} & \red{36.6} \\
Relation Reasoning & \red{\textbf{56.0}} & \red{52.4} & \red{54.8} \\
Action Counting & \red{27.9} & \red{24.8} & \red{\textbf{28.5}} \\
Text and Diagram Understanding & \red{\textbf{62.7}} & \red{56.0} & \red{50.7} \\
Causal Reasoning & \red{\textbf{61.6}} & \red{57.6} & \red{58.3} \\
Human Emotions & \red{\textbf{50.0}} & \red{49.0} & \red{44.9} \\
Hallucination & \red{44.4} & \red{\textbf{53.3}} & \red{42.2} \\
Anomaly Recognition & \red{\textbf{44.3}} & \red{39.2} & \red{43.0} \\
Human Interaction & \red{\textbf{45.5}} & \red{43.9} & \red{44.7} \\
Emotion Change & \red{51.0} & \red{51.0} & \red{\textbf{56.2}} \\
Scene Recognition & \red{\textbf{49.4}} & \red{44.4} & \red{\textbf{49.4}} \\
Object State Change & \red{\textbf{47.4}} & \red{43.2} & \red{\textbf{47.4}} \\
Object Existence Recognition & \red{54.2} & \red{53.3} & \red{\textbf{55.1}} \\
\bottomrule
\end{tabular}
\end{table}

\red{\textbf{Overall and domain-level results.}
Our method remains within 1.4 points of dense overall and is consistently
closer to dense than OmniDrop across the three broad task domains. Dense is
still strongest on most content domains.}

\red{\textbf{Category-level strengths.}
Our method leads on games, event sorting, audio recognition, emotion change,
and object-existence recognition, whereas OmniDrop leads on film and TV,
audio counting, and hallucination.}
\endgroup

\section{Additional Pruning Analyses and Ablations}
\label{sec:appendix_pruning}

\subsection{Additional Spatial Selector Ablation}
\label{sec:appendix_spatial_selector}

\begin{center}
\centering
\captionsetup{type=table}
\caption{\textbf{Additional spatial selector comparison on AVUT.}
The experiments use spatial pruning at L7, 60\% spatial retention, and a fixed
30\% suffix at L29.
Selector
time is the mean per example over all 1,696 questions on an A100.}
\label{tab:appendix_spatial_selector}
\scriptsize
\setlength{\tabcolsep}{3.2pt}
\begin{tabular}{@{}lccc@{}}
\toprule
\textbf{Selector} & \textbf{Acc.} &
\shortstack{\textbf{Selector}\\\textbf{time (s)}} \\
\midrule
Local FPS & \textbf{63.4}  & \textbf{0.255} \\
Local LBG (hard) & 62.6 & 7.525 \\
Global FPS & 61.3  & 5.904 \\
Global LBG (hard) & 61.5  & 16.868 \\
\bottomrule
\end{tabular}
\end{center}

Linde-Buzo-Gray (LBG) quantization~\cite{linde1980algorithm} clusters feature vectors
in representation space and retains the vector nearest each learned centroid,
whereas FPS greedily selects mutually distant vectors to maximize feature-space
coverage. 
We therefore evaluate it as an alternative to FPS for spatial pruning.
Local, per-frame FPS is 2.1 points stronger than global FPS because it
guarantees coverage of every frame. The same allocation constraint improves
hard LBG by 1.1 points. Local FPS is the strongest selector overall, exceeding
local hard LBG by 0.8 points. These comparisons have essentially identical
decoder FLOPs because all four selectors retain the same number of tokens.
However, the operations needed for the LBG algorithm make selection much slower than FPS.
On the matched A100 runs, global LBG takes 16.868 s
per example, 2.9$\times$ the 5.904 s of global FPS; global FPS is itself
23.2$\times$ slower than per-frame FPS. 
Although inefficient in our implementation, LBG may become practical with an
optimized spatial-pruning implementation. This result also highlights that the
selector itself can be improved while retaining the same pruning point in
\encoderegime. We leave this direction to future work.

\subsection{Accuracy-Compute Trade-offs Across Budgets}
\label{sec:appendix_compute_sweep}

\begin{figure}[!t]
\centering
\includegraphics[width=\linewidth]{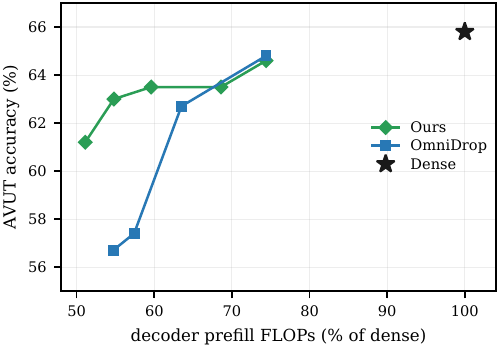}
\caption{\textbf{Accuracy-compute frontier on AVUT under \AVT{}.}
Decoder prefill FLOPs are normalized to dense inference, shown as
the star. From low to high compute, our points retain
0.15/0.30/0.60/1.00 of the post-L29 visual suffix with 60\% spatial
retention; the additional high-compute point uses 70\% spatial retention and
95\% suffix retention. The connected
\texttt{OmniDrop} sweep uses $p_i{=}0.02$ and
$p_f{=}0.73/0.64/0.45/0.224$.}
\label{fig:appendix_compute_sweep}
\end{figure}

\IfFileExists{figures/appendix_compute_frontier_time.pdf}{%
\begin{figure}[!t]
\centering
\includegraphics[width=\linewidth]{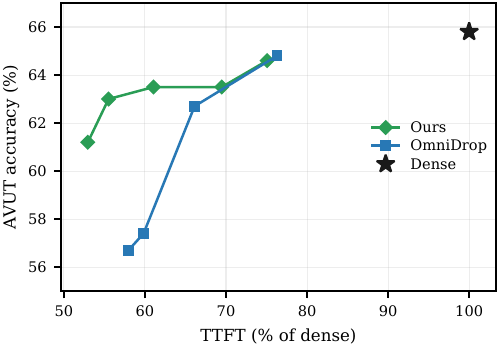}
\caption{\textbf{Accuracy--latency frontier on AVUT under \AVT{}.}
We show the \texttt{Ours} and \texttt{OmniDrop} configurations from
Figure~\ref{fig:appendix_compute_sweep}. Filled points show matched H100 time
to first token (TTFT), including selector overhead. Each measured latency is the
median of 10 repetitions after three warm-up runs.}
\label{fig:appendix_time_sweep}
\end{figure}
}{}

Figure~\ref{fig:appendix_compute_sweep} compares our method with
\texttt{OmniDrop} across compute budgets on AVUT.
Our fixed-60\%-spatial sweep reaches 61.2--63.5\% over
51.1--68.6\% dense FLOPs; the rightmost pruned point shows that removing the
late pruning stage spends another 9.0 points of FLOPs without improving over
the 60\%-suffix setting. At the additional matched high-compute point, our
method reaches 64.6\% and \texttt{OmniDrop} 64.8\%, both at 74.4\% FLOPs,
showing that the two methods converge as pruning becomes mild. At the low end,
\texttt{OmniDrop} obtains 56.7\% at 54.7\% FLOPs, compared with our 61.2\%
at 51.1\% FLOPs; spending 63.5\% FLOPs raises
it to 62.7\%.
Our method therefore has an advantage over \texttt{OmniDrop} across the
low-to-intermediate compute regime, indicating that the main-paper result is
not an artifact of one retention ratio.

\IfFileExists{figures/appendix_compute_frontier_time.pdf}{%
Figure~\ref{fig:appendix_time_sweep} repeats the comparison using measured time to first token (TTFT),
capturing implementation and parallelization effects that are absent
from the FLOP count. Dense inference takes 1,380\,ms on the H100. Our four
settings take 730--958\,ms (52.9--69.5\% of dense), compared with
799--910\,ms for \texttt{OmniDrop}.
The method-specific linear fits estimate the 74.4\%-FLOPs points at
1,036\,ms for ours (75.1\% of dense) and 1,053\,ms for \texttt{OmniDrop}
(76.3\% of dense); these extrapolated values form the rightmost points of the
corresponding curves.
At similar latency, our 30\%-suffix setting reaches 63.4\% at 766\,ms, while
\texttt{OmniDrop}'s fastest setting reaches 56.7\% at 799\,ms; our 60\%-suffix
setting reaches 63.5\% at 841\,ms, compared with 62.7\% at 910\,ms for
\texttt{OmniDrop}'s most accurate setting. 
}{}

\subsection{Regime-Aligned Adaptation of Existing Pruning Methods}
\label{sec:appendix_readapt}

Encoder-based pruning methods usually compress tokens either immediately after
a modality encoder or later inside the language decoder. Gemma has no explicit
encoder boundary, so a direct transfer places the former operation on the raw
input embeddings (L0). Our regime-aligned transfer instead applies that
operation after L7, when sensory features have formed, and postpones decoder
pruning to L29, after strong cross-modal mixing subsides.

Table~\ref{tab:appendix_readapt} reports the configurations that were actually
evaluated. \texttt{VisionZip}~\cite{yang2025visionzip} compresses visual tokens
once; \texttt{OmniZip}~\cite{tao2025omnizip} jointly compresses audio and visual
tokens; \texttt{OmniDrop}~\cite{park2026omnidrop} combines an early keep step
for each modality with progressive query-guided pruning; and
\texttt{FastAV}~\cite{jung2026fastav} uses last-query attention for late
selection. All pruned runs use \AVT{}. The regime-aligned rows target roughly
54\% decoder prefill FLOPs; the two unmodified baselines are shown at
their original 57.4--57.8\% operating points.
When changing the pruning layers, we adjust the retention rates so that
the compared variants preserve approximately the same decoder-prefill FLOPs.

\begin{table*}[!htbp]
\centering
\caption{\textbf{Regime-aligned adaptation on AVUT.}
The early and late columns give the actual pruning locations. Best observed
accuracy within each family is bold. All rows contain the complete 1,696-question
evaluation.}
\label{tab:appendix_readapt}
\footnotesize
\setlength{\tabcolsep}{3.0pt}
\renewcommand{\arraystretch}{1.0}
\begin{tabular}{@{}llcccc@{}}
\toprule
\textbf{Method} & \textbf{Variant} & \textbf{Early pruning} &
\textbf{Late pruning} & \textbf{Acc.} & \textbf{FLOPs} \\
\midrule
Dense & Default order (\VTA{}) & --- & --- & 56.0 & 100.0 \\
      & Organized order (\AVT{}) & --- & --- & \textbf{65.8} & 100.0 \\
\midrule
\texttt{VisionZip} & Direct transfer & L0 & --- & 53.4 & 54.2 \\
      & Regime-aligned & L7 & --- & \textbf{57.8} & 54.2 \\
\midrule
\texttt{OmniZip} & Direct transfer & L0 A+V & --- & \textbf{55.3} & 53.6 \\
      & Regime-aligned & L7 A+V & --- & 54.7 & 54.3 \\
\midrule
\texttt{OmniDrop} & Unmodified & --- & L5+ & 57.4 & 57.4 \\
      & Direct two-stage & L0 A+V & L5+ & 58.8 & 54.0 \\
      & L7-aligned & L7 A+V & L11+ & 61.0 & 54.0 \\
      & L7/L29-aligned & L7 A+V & L29+ & \textbf{61.3} & 54.0 \\
\midrule
\texttt{FastAV} & Unmodified & --- & L24 prefix; L29+ query & 14.3 & 57.8 \\
      & Regime-aligned & L7 FPS & L29+ query & \textbf{57.1} & 54.1 \\
\midrule
\textbf{Ours} & n/a & L7 FPS & L29 suffix & \textbf{63.4} & 54.8 \\
\bottomrule
\end{tabular}
\end{table*}

\textbf{L7 helps when the selector operates on formed unimodal features.}
For the fully evaluated OmniDrop comparison, moving the early A+V keep step
from L0 to L7 raises accuracy from 58.8\% to 61.0\% at the same 54.0\% FLOPs.
VisionZip shows the same direction, improving from
53.4\% to 57.8\% ($+4.4$ points) at 54.2\% FLOPs. OmniZip is the exception:
moving its joint
audio--visual compression to L7 changes accuracy from 55.3\% to 54.7\%.

\textbf{Delaying late pruning gives a smaller additional gain.}
With OmniDrop's L7 keep step fixed, moving progressive query-guided pruning
from L11 to L29 improves 61.0\% to 61.3\% ($+0.3$ points). The fully aligned
variant is $+2.5$ points above the direct two-stage transfer and $+3.9$ points
above unmodified OmniDrop while using 3.4 points fewer FLOPs.

\textbf{FastAV adaptation preserves its query selector but realigns its pruning stages.}
Unmodified FastAV first applies a global cut at L24 that retains a prefix of
each sensory stream, then progressively prunes tokens using last-query
attention from L29 onward. Prefix retention is poorly matched to Gemma under
\AVT{} because it removes later frames even though temporal coverage remains
important during mixing and late visual readout. We therefore replace only
this first cut with 60\% per-frame FPS at L7: features are sufficiently formed
for similarity-based selection, while selecting within every frame preserves
the full temporal span. We retain FastAV's defining last-query attention rule
and apply it after the L29 mixing boundary. This regime-aligned adaptation
raises accuracy from 14.3\% at 57.8\% FLOPs to 57.1\% at 54.1\% FLOPs
($+42.8$ points), matching the result reported in the main paper.

\textbf{Suffix retention remains better suited to Gemma's late readout.}
At comparable compute, our suffix-based method reaches 63.4\%, compared with
57.1\% for the regime-aligned FastAV last-query selector, a 6.3-point gain.
Retaining the most recent visual tokens keeps them accessible to Gemma's
sliding-window layers.

\subsection{Remaining Ablations}
\label{sec:remaining_ablations}

These diagnostics use the native-attention L7/L29 recipe with 60\% spatial
retention and 30\% late retention, so they isolate the effect of the spatial and
late selection rules at the final pruning depths.

\begin{center}
\begin{minipage}{\columnwidth}
\centering
\captionsetup{type=table}
\caption{\textbf{Shared-rule diagnostic on AVUT.}
Accuracy is a percentage; all rows contain 1,696 questions.}
\label{tab:appendix_shared_rule}
\scriptsize
\setlength{\tabcolsep}{5pt}
\begin{tabular}{@{}llc@{}}
\toprule
\textbf{Spatial rule} & \textbf{Late rule} & \textbf{Acc.} \\
\midrule
FPS & recency & \textbf{63.4} \\
recency & recency & 60.0  \\
FPS & FPS & 38.7 \\
recency & FPS & 44.2 \\
\bottomrule
\end{tabular}
\end{minipage}
\end{center}

The full $2{\times}2$ control supports assigning diversity to spatial pruning
and recency to readout. Reusing recency at both stages costs 3.4 points, while
using FPS for late readout is substantially worse regardless of the spatial
rule, consistent with the sliding-window-aware suffix analysis.

\section{Transfer Across Encoder-Free Architectures}
\label{sec:appendix_architecture_transfer}

Inkling-Small has 42 layers rather than Gemma's 48. We therefore transfer the
discovered regime boundaries by relative depth and select the nearest
full-attention layers, mapping Gemma's L7 spatial-pruning point to Inkling L5
and its L29 readout-pruning point to Inkling L23. This is an analysis-derived
transfer of the \encoderegime--\mixregime--\readregime{} schedule, not a layer
sweep tuned on Inkling-Small.

Our initial transfer using the Gemma $r_{\mathrm{sp}}$ and $r_{\mathrm{read}}$ values suggested that
Inkling-Small was particularly resilient to pruning, with little degradation across methods. We
therefore evaluated a stricter operating point, reducing the spatial retention
ratio while preserving the transferred L5 and L23 pruning boundaries. For a
controlled comparison, we also adjust the baseline retention parameters to
approximately the same decoder-compute budget. Table~\ref{tab:inkling_low_compute}
reports the resulting AVUT evaluation.

\begin{center}
\begin{minipage}{\linewidth}
\centering
\captionsetup{type=table}
\caption{\textbf{Method architectural transfer to Inkling-Small on AVUT.}
Accuracy is reported overall and for all six AVUT task categories. FLOPs are
decoder prefill counts, normalized to dense inference and averaged over the
complete 1,696-question evaluation set. The pruning layers are transferred by
relative depth without an Inkling layer sweep.}
\label{tab:inkling_low_compute}
\footnotesize
\setlength{\tabcolsep}{1.5pt}
\arrayrulecolor{black!45}
\begin{tabular}{@{}l>{\columncolor{tableflops}}c>{\columncolor{tableoverall}}c:cccccc@{}}
\toprule
\textbf{Method} & \textbf{FLOPs} & \textbf{Overall} &
\textbf{Event} & \textbf{OCR} & \textbf{Object} & \textbf{Info.} &
\textbf{Count} & \textbf{Char.} \\
\midrule
Dense \AVT{} & 100.0 & \textbf{65.7} & 47.6 & \textbf{69.1} & \textbf{61.7} & 82.9 & \textbf{48.7} & \textbf{65.2} \\
\hdashline
\texttt{FastAV} & 46.6 & 54.9 & 39.3 & 60.6 & 51.3 & 69.6 & 34.2 & 55.1 \\
\texttt{OmniDrop} & 46.6 & 55.8 & 42.3 & 58.6 & 53.6 & 67.1 & 41.0 & 57.1 \\
\textbf{Ours} & 47.8 & 61.7 & \textbf{51.8} & 65.1 & 54.3 & \textbf{83.9} & 46.2 & 57.3 \\
\bottomrule
\end{tabular}
\arrayrulecolor{black}
\end{minipage}
\end{center}

At this stricter budget, our transferred schedule remains within 4.0 points of
dense accuracy and outperforms \texttt{OmniDrop} and \texttt{FastAV} by 5.9 and
6.8 points, respectively. It is the strongest pruned method in every AVUT
category. In particular, it reaches 51.8\% on Audio Event Location and 83.9\%
on Audio Information Extraction, exceeding dense by 4.2 and 1.0 points,
respectively. Its advantage over the stronger baseline in each category ranges
from 0.2 points on Audio Character Matching to 14.3 points on Audio Information
Extraction. As in the Gemma AVHBench results, this pattern suggests that
removing redundant visual tokens can preserve, and occasionally improve, the
model's use of audio evidence.
These results suggest that both our findings and pruning method generalize to other encoder-free omnimodal models.

